\documentclass[10pt,twocolumn,letterpaper]{article}

\usepackage[pagenumbers]{cvpr} %

\usepackage{cuted} %

\usepackage{currfile} %

\usepackage{caption} %

\usepackage[dvipsnames]{xcolor}
\usepackage[normalem]{ulem}
\newif\iffinal
\finalfalse %
\newcommand{\newauthor}[2]{%
  \colorlet{author#1}{#2}%
  \iffinal
    \expandafter\newcommand\csname r#1\endcsname[1]{}%
    \expandafter\newcommand\csname e#1\endcsname[1]{##1}%
  \else
    \expandafter\newcommand\csname r#1\endcsname[1]{\textcolor{author#1}{\sout{##1}}}%
    \expandafter\newcommand\csname e#1\endcsname[1]{{\leavevmode\color{author#1}##1}}%
  \fi
}

\newauthor{AP}{blue}
\newauthor{DS}{OliveGreen}
\newauthor{JV}{red}
\newauthor{RB}{Magenta}

\definecolor{slAccent}{HTML}{5B7FB6}%
\definecolor{slSecond}{HTML}{2A3F5F}%
\definecolor{slThird}{HTML}{3E8E7E}%
\definecolor{slFourth}{HTML}{8A7DBE}%
\definecolor{slInk}{HTML}{2E2E2E}\definecolor{slMute}{HTML}{8A8A8A}\definecolor{slLine}{HTML}{C9C8C3}%
\definecolor{slPanel}{HTML}{F6F6F4}\definecolor{slTrack}{HTML}{C9C9C6}%
\definecolor{slR}{HTML}{C8553D}\definecolor{slG}{HTML}{4E9A5B}\definecolor{slB}{HTML}{4A6FB5}%

\usepackage{tikz}
\usetikzlibrary{positioning,calc,arrows.meta,fit,backgrounds,shapes.misc}
\usepackage{pgfplots}
\pgfplotsset{compat=1.17}

\definecolor{phfill}{gray}{0.82}   %
\definecolor{phline}{gray}{0.62}   %
\definecolor{phtext}{gray}{0.40}   %
\definecolor{phlight}{gray}{0.94}  %
\definecolor{phours}{RGB}{30,130,76}   %
\definecolor{phaccent}{RGB}{200,40,100} %

\tikzset{
  ph/.style 2 args={draw=phline, fill=phfill, line width=0.3pt,
    minimum width=#1, minimum height=#2, inner sep=0pt, outer sep=0pt,
    font=\scriptsize\sffamily, text=phtext, align=center},
  phours/.style={draw=phours, line width=1.2pt},
  phbox/.style={draw=phline, fill=phlight, rounded corners=2pt,
    font=\scriptsize\sffamily, align=center, inner sep=3pt},
  phmodule/.style={draw=phaccent, fill=white, rounded corners=2pt, line width=0.6pt,
    font=\scriptsize\sffamily\bfseries, text=phaccent, align=center, inner sep=3pt},
  phlabel/.style={font=\scriptsize\sffamily, text=black, align=center, inner sep=1pt},
  phsmall/.style={font=\tiny\sffamily, text=phtext, align=center, inner sep=1pt},
  pharrow/.style={-{Latex[length=1.6mm,width=1.4mm]}, draw=phline, line width=0.6pt},
}

\usepackage{xurl}%

\definecolor{cvprblue}{rgb}{0.21,0.49,0.74}
\usepackage[pagebackref,breaklinks,colorlinks,allcolors=cvprblue]{hyperref}

\def\confName{CVPR}
\def\confYear{2027}

\title{SlideIt: Translating Generative Visual Intent into Parametric Structure-Preserving Photo Editing}

\author{
Abril Pinyol$^{1,2}$\quad
David Serrano-Lozano$^{1,2}$\quad
Javier Vazquez-Corral$^{1,2}$\quad
Ramon Baldrich$^{1,2}$\\
$^1$ Universitat Autònoma de Barcelona \quad $^2$ Computer Vision Center\\
{\tt\small apinyol@cvc.uab.cat}\quad\href{https://color.cvc.uab.cat/slideit/}{\small Project page}
}

\begin{document}

\twocolumn[{%
\renewcommand\twocolumn[1][]{#1}%
\maketitle
\begin{center}
  \vspace*{-0.7em}%
  \captionsetup{type=figure}
  \begingroup
\makeatletter
\@ifpackageloaded{tikz}{}{\PackageError{teaser5_figure}{Add \string\usepackage{tikz} to the preamble of main.tex}{}}%
\def\tzDir{fig/fig_teaser}%
\def\tzRows{ui005-aurora, ui013-lantern-night, ui016-sunrise}%
\def\tzSlider{ui005-aurora}%
\def\tzStep{075}%
\def\tzTweak{brighter}\def\tzTweakLabel{brighter}%
\def\tzLeftFrac{0.40}%
\colorlet{tzaccent}{slAccent}%
\tikzset{tzsep/.style={draw=black!22, line width=0.9pt}}%
\def\tzLabel{fig:teaser}%
\def\tzCaption{\textbf{SlideIt} copies the look of a generative edit without its hallucinated content.
  \emph{Left:} given a photo and a reference (here a FLUX.2 text edit, with the style name shown in the corner), SlideIt predicts
  40 interpretable photo-editing controls that reproduce the look on the original photo, without modifying the input original content. \emph{Right:} the look is a slider from the input ($s{=}0$) to the full look ($s{=}1$), and
  every predicted control remains editable: here two of them are changed by hand at $s{=}0.75$.}%
\colorlet{tzink}{slInk}\colorlet{tzmute}{slMute}\colorlet{tzline}{slLine}%
\colorlet{pnbg}{slPanel}\colorlet{pntrack}{slTrack}%
\def\tzPicture{%
{\sffamily
\begin{tikzpicture}[x=1pt, y=1pt, every node/.style={inner sep=0pt, text=tzink},
    tag/.style={fill=black, fill opacity=0.6, text opacity=1, text=white, font=\tiny, inner xsep=2pt,
                inner ysep=1.3pt, rounded corners=1pt},
    hd/.style={font=\scriptsize, anchor=base}, pn/.style={font=\fontsize{4.8}{5}\selectfont, text=tzink},
    arr/.style={-stealth, line width=0.5pt, draw=tzmute}]
  \foreach \id [count=\n] in \tzRows {\xdef\tzN{\n}}%
  \pgfmathsetmacro{\TW}{\textwidth}\pgfmathsetmacro{\G}{2.5}\pgfmathsetmacro{\SEP}{14}\pgfmathsetmacro{\HD}{11}%
  \pgfmathsetmacro{\LW}{\tzLeftFrac*\TW}\pgfmathsetmacro{\c}{(\LW-2*\G)/3}\pgfmathsetmacro{\rh}{\c*2/3}%
  \pgfmathsetmacro{\HL}{\HD+\tzN*\rh+(\tzN-1)*\G}%
  \node[hd] at ({\c/2},-8) {Input};
  \node[hd] at ({1.5*\c+\G},-8) {FLUX.2 (reference)};
  \node[hd, text=tzaccent] at ({2.5*\c+2*\G},-8) {SlideIt (ours)};
  \foreach \id [count=\i from 0] in \tzRows {
    \def\mpUa{0.591}%
\def\mpUb{-0.052}%
\def\mpUc{0.134}%
\def\mpUd{0.155}%
\def\mpCR{(0.000,0.000)(0.050,0.043)(0.100,0.085)(0.150,0.132)(0.200,0.189)(0.250,0.256)(0.300,0.329)(0.350,0.404)(0.400,0.489)(0.450,0.573)(0.500,0.640)(0.550,0.686)(0.600,0.722)(0.650,0.758)(0.700,0.799)(0.750,0.844)(0.800,0.887)(0.850,0.922)(0.900,0.950)(0.950,0.975)(1.000,1.000)}
\def\mpCG{(0.000,0.000)(0.050,0.059)(0.100,0.118)(0.150,0.176)(0.200,0.230)(0.250,0.283)(0.300,0.335)(0.350,0.390)(0.400,0.452)(0.450,0.514)(0.500,0.567)(0.550,0.606)(0.600,0.640)(0.650,0.675)(0.700,0.718)(0.750,0.767)(0.800,0.817)(0.850,0.865)(0.900,0.910)(0.950,0.955)(1.000,1.000)}
\def\mpCB{(0.000,0.000)(0.050,0.064)(0.100,0.128)(0.150,0.190)(0.200,0.247)(0.250,0.303)(0.300,0.353)(0.350,0.392)(0.400,0.419)(0.450,0.443)(0.500,0.475)(0.550,0.526)(0.600,0.593)(0.650,0.656)(0.700,0.702)(0.750,0.739)(0.800,0.775)(0.850,0.820)(0.900,0.877)(0.950,0.939)(1.000,1.000)}
\def\mpCRh{(0.000,0.000)(0.050,0.046)(0.100,0.092)(0.150,0.141)(0.200,0.195)(0.250,0.253)(0.300,0.315)(0.350,0.377)(0.400,0.444)(0.450,0.511)(0.500,0.570)(0.550,0.619)(0.600,0.662)(0.650,0.704)(0.700,0.750)(0.750,0.797)(0.800,0.843)(0.850,0.886)(0.900,0.925)(0.950,0.962)(1.000,1.000)}
\def\mpCGh{(0.000,0.000)(0.050,0.054)(0.100,0.109)(0.150,0.163)(0.200,0.215)(0.250,0.266)(0.300,0.317)(0.350,0.370)(0.400,0.426)(0.450,0.482)(0.500,0.533)(0.550,0.578)(0.600,0.620)(0.650,0.662)(0.700,0.709)(0.750,0.758)(0.800,0.809)(0.850,0.857)(0.900,0.905)(0.950,0.953)(1.000,1.000)}
\def\mpCBh{(0.000,0.000)(0.050,0.057)(0.100,0.114)(0.150,0.170)(0.200,0.223)(0.250,0.276)(0.300,0.326)(0.350,0.371)(0.400,0.409)(0.450,0.446)(0.500,0.487)(0.550,0.539)(0.600,0.597)(0.650,0.653)(0.700,0.701)(0.750,0.744)(0.800,0.787)(0.850,0.835)(0.900,0.889)(0.950,0.944)(1.000,1.000)}
\def\mpText{give it a vintage film photo look with faded warm colors and light leaks}
    \pgfmathsetmacro{\yy}{-\HD-\i*(\rh+\G)}%
    \foreach \f [count=\j from 0] in {input, ref, ours}{
      \node[anchor=north west] at ({\j*(\c+\G)},\yy) {\includegraphics[width=\c pt, height=\rh pt]{\tzDir/rows/\id/\f.jpg}};
    }
    \node[tag, anchor=south west, font=\tiny\itshape] at ({\c+\G+1.5},{\yy-\rh+1.5}) {``\tzShort''};
    \draw[tzaccent, line width=1.5pt] ({2*(\c+\G)},\yy) rectangle ({3*\c+2*\G},{\yy-\rh});
  }
  \draw[tzsep] ({\LW+\SEP/2},-2) -- ({\LW+\SEP/2},{-\HL});
  \pgfmathsetmacro{\X}{\LW+\SEP}\pgfmathsetmacro{\RW}{\TW-\X}%
  \pgfmathsetmacro{\sw}{(\RW-4*\G)/5}\pgfmathsetmacro{\sh}{\sw*2/3}%
  \node[hd, anchor=base west] at (\X,-8) {One slider \textcolor{tzmute}{\tiny from the input to the full look}};
  \pgfmathsetmacro{\Yk}{-\HD-\sh-5}%
  \pgfmathsetmacro{\stepk}{\the\numexpr\tzStep\relax/25}%
  \draw[tzline, line width=1.4pt, line cap=round] ({\X+\sw/2},\Yk) -- ({\X+4*(\sw+\G)+\sw/2},\Yk);
  \draw[tzaccent, line width=1.4pt, line cap=round] ({\X+\sw/2},\Yk) -- ({\X+\stepk*(\sw+\G)+\sw/2},\Yk);
  \foreach \f/\s [count=\k from 0] in {s000/0, s025/.25, s050/.5, s075/.75, s100/1}{
    \pgfmathsetmacro{\xx}{\X+\k*(\sw+\G)}%
    \node[anchor=north west] at (\xx,-\HD) {\includegraphics[width=\sw pt, height=\sh pt]{\tzDir/rows/\tzSlider/\f.jpg}};
    \node[tag, anchor=south west] at ({\xx+1.5},{-\HD-\sh+1.5}) {$s{=}\s$};
    \draw[tzmute, line width=0.5pt] ({\xx+\sw/2},{\Yk+1.6}) -- ({\xx+\sw/2},{\Yk+3.8});
  }
  \pgfmathsetmacro{\kx}{\X+\stepk*(\sw+\G)+\sw/2}%
  \draw[tzaccent, line width=1.5pt] ({\X+\stepk*(\sw+\G)},-\HD) rectangle ({\X+\stepk*(\sw+\G)+\sw},{-\HD-\sh});
  \draw[tzaccent, line width=0.9pt, fill=white] (\kx,\Yk) circle (2.6pt);
  \def\tzSa{-0.049}%
\def\tzSb{-0.124}%
\def\tzSc{-0.450}%
\def\tzSd{0.235}%
\def\tzSe{0.054}%
\def\tzSf{0.023}%
\def\tzSg{0.050}%
\def\tzSh{0.072}%
\def\tzSi{0.380}%
\def\tzSj{-0.005}%
\def\tzSk{0.066}%
\def\tzSl{0.413}%
\def\tzCR{(0.000,0.000)(0.050,0.060)(0.100,0.122)(0.150,0.175)(0.200,0.214)(0.250,0.244)(0.300,0.272)(0.350,0.301)(0.400,0.330)(0.450,0.360)(0.500,0.399)(0.550,0.459)(0.600,0.539)(0.650,0.617)(0.700,0.678)(0.750,0.732)(0.800,0.784)(0.850,0.837)(0.900,0.892)(0.950,0.946)(1.000,1.000)}
\def\tzCG{(0.000,0.000)(0.050,0.046)(0.100,0.091)(0.150,0.138)(0.200,0.186)(0.250,0.238)(0.300,0.287)(0.350,0.326)(0.400,0.353)(0.450,0.378)(0.500,0.414)(0.550,0.488)(0.600,0.594)(0.650,0.692)(0.700,0.755)(0.750,0.804)(0.800,0.847)(0.850,0.888)(0.900,0.927)(0.950,0.963)(1.000,1.000)}
\def\tzCB{(0.000,0.000)(0.050,0.061)(0.100,0.124)(0.150,0.177)(0.200,0.213)(0.250,0.240)(0.300,0.265)(0.350,0.294)(0.400,0.324)(0.450,0.358)(0.500,0.399)(0.550,0.459)(0.600,0.534)(0.650,0.609)(0.700,0.670)(0.750,0.724)(0.800,0.776)(0.850,0.831)(0.900,0.887)(0.950,0.943)(1.000,1.000)}
\expandafter\def\csname tzTwarmera\endcsname{0.401}
\expandafter\def\csname tzTwarmerb\endcsname{-0.124}
\expandafter\def\csname tzTwarmerc\endcsname{-0.450}
\expandafter\def\csname tzTwarmerd\endcsname{0.235}
\expandafter\def\csname tzTwarmere\endcsname{0.054}
\expandafter\def\csname tzTwarmerf\endcsname{0.023}
\expandafter\def\csname tzTwarmerg\endcsname{0.050}
\expandafter\def\csname tzTwarmerh\endcsname{0.072}
\expandafter\def\csname tzTwarmeri\endcsname{0.380}
\expandafter\def\csname tzTwarmerj\endcsname{-0.005}
\expandafter\def\csname tzTwarmerk\endcsname{0.066}
\expandafter\def\csname tzTwarmerl\endcsname{0.413}
\expandafter\def\csname tzTcoolera\endcsname{-0.499}
\expandafter\def\csname tzTcoolerb\endcsname{-0.124}
\expandafter\def\csname tzTcoolerc\endcsname{-0.450}
\expandafter\def\csname tzTcoolerd\endcsname{0.235}
\expandafter\def\csname tzTcoolere\endcsname{0.054}
\expandafter\def\csname tzTcoolerf\endcsname{0.023}
\expandafter\def\csname tzTcoolerg\endcsname{0.050}
\expandafter\def\csname tzTcoolerh\endcsname{0.072}
\expandafter\def\csname tzTcooleri\endcsname{0.380}
\expandafter\def\csname tzTcoolerj\endcsname{-0.005}
\expandafter\def\csname tzTcoolerk\endcsname{0.066}
\expandafter\def\csname tzTcoolerl\endcsname{0.413}
\expandafter\def\csname tzTbrightera\endcsname{-0.049}
\expandafter\def\csname tzTbrighterb\endcsname{-0.124}
\expandafter\def\csname tzTbrighterc\endcsname{-0.150}
\expandafter\def\csname tzTbrighterd\endcsname{0.235}
\expandafter\def\csname tzTbrightere\endcsname{0.054}
\expandafter\def\csname tzTbrighterf\endcsname{0.473}
\expandafter\def\csname tzTbrighterg\endcsname{0.050}
\expandafter\def\csname tzTbrighterh\endcsname{0.072}
\expandafter\def\csname tzTbrighteri\endcsname{0.380}
\expandafter\def\csname tzTbrighterj\endcsname{-0.005}
\expandafter\def\csname tzTbrighterk\endcsname{0.066}
\expandafter\def\csname tzTbrighterl\endcsname{0.413}
\expandafter\def\csname tzTpunchiera\endcsname{-0.049}
\expandafter\def\csname tzTpunchierb\endcsname{-0.124}
\expandafter\def\csname tzTpunchierc\endcsname{-0.450}
\expandafter\def\csname tzTpunchierd\endcsname{0.635}
\expandafter\def\csname tzTpunchiere\endcsname{0.054}
\expandafter\def\csname tzTpunchierf\endcsname{0.023}
\expandafter\def\csname tzTpunchierg\endcsname{0.050}
\expandafter\def\csname tzTpunchierh\endcsname{0.072}
\expandafter\def\csname tzTpunchieri\endcsname{0.380}
\expandafter\def\csname tzTpunchierj\endcsname{-0.005}
\expandafter\def\csname tzTpunchierk\endcsname{0.066}
\expandafter\def\csname tzTpunchierl\endcsname{0.763}
\expandafter\def\csname tzTsoftera\endcsname{-0.049}
\expandafter\def\csname tzTsofterb\endcsname{-0.124}
\expandafter\def\csname tzTsofterc\endcsname{-0.450}
\expandafter\def\csname tzTsofterd\endcsname{-0.115}
\expandafter\def\csname tzTsoftere\endcsname{-0.346}
\expandafter\def\csname tzTsofterf\endcsname{0.023}
\expandafter\def\csname tzTsofterg\endcsname{0.050}
\expandafter\def\csname tzTsofterh\endcsname{0.072}
\expandafter\def\csname tzTsofteri\endcsname{0.380}
\expandafter\def\csname tzTsofterj\endcsname{-0.305}
\expandafter\def\csname tzTsofterk\endcsname{0.066}
\expandafter\def\csname tzTsofterl\endcsname{0.413}
\expandafter\def\csname tzTmuteda\endcsname{-0.049}
\expandafter\def\csname tzTmutedb\endcsname{-0.124}
\expandafter\def\csname tzTmutedc\endcsname{-0.450}
\expandafter\def\csname tzTmutedd\endcsname{0.235}
\expandafter\def\csname tzTmutede\endcsname{0.054}
\expandafter\def\csname tzTmutedf\endcsname{0.023}
\expandafter\def\csname tzTmutedg\endcsname{0.050}
\expandafter\def\csname tzTmutedh\endcsname{0.072}
\expandafter\def\csname tzTmutedi\endcsname{0.380}
\expandafter\def\csname tzTmutedj\endcsname{-0.005}
\expandafter\def\csname tzTmutedk\endcsname{-0.234}
\expandafter\def\csname tzTmutedl\endcsname{-0.087}
  \pgfmathsetmacro{\Yb}{\Yk-14}\pgfmathsetmacro{\Ybot}{-\HL}\pgfmathsetmacro{\PH}{\Yb-\Ybot}%
  \pgfmathsetmacro{\IWd}{0.28*\RW}\pgfmathsetmacro{\IHt}{\IWd*2/3}%
  \pgfmathsetmacro{\PW}{\RW-\IWd-12}\pgfmathsetmacro{\Xi}{\X+\PW+12}%
  \pgfmathsetmacro{\pstep}{\the\numexpr\tzStep\relax/100}%
  \node[hd, anchor=base west] at (\X,{\Yb+3}) {Controls at $s{=}\pstep$ \textcolor{tzmute}{\tiny 40 in total, all editable}};
  \draw[arr, rounded corners=2pt] (\kx,{\Yk-3}) |- ({\X+\PW-10},{\Yk-5.5}) -- ({\X+\PW-10},{\Yb+0.5});
  \draw[tzline, line width=0.4pt, fill=pnbg, rounded corners=2pt] (\X,\Yb) rectangle ({\X+\PW},\Ybot);
  \pgfmathsetmacro{\FT}{15}%
  \pgfmathsetmacro{\GT}{0}%
  \pgfmathsetmacro{\RHt}{(\PH-\FT-2*\GT-4)/6}%
  \pgfmathsetmacro{\cw}{(\PW-12)/2}\pgfmathsetmacro{\LBW}{27}\pgfmathsetmacro{\VW}{10}%
  \pgfmathsetmacro{\SL}{\cw-\LBW-\VW-4}%
  \foreach \k/\n/\col/\rr [count=\r from 0] in {a/Temp/0/0, b/Tint/0/1, i/Texture/0/2, j/Clarity/0/3,
      k/Vibrance/0/4, l/Saturation/0/5, c/Exposure/1/0, d/Contrast/1/1, e/Highlights/1/2, f/Shadows/1/3,
      g/Whites/1/4, h/Blacks/1/5}{
    \pgfmathsetmacro{\gx}{\X+3+\col*(\cw+6)}\pgfmathsetmacro{\xs}{\gx+\LBW}%
    \pgfmathsetmacro{\yy}{\Yb-2-\GT-(\col==0 ? (\rr+0.5)*\RHt+(\rr>1)*\GT : (\rr+0.5)*(\RHt+\GT/6))}%
    \pgfmathsetmacro{\u}{\csname tzT\tzTweak\k\endcsname}\pgfmathsetmacro{\up}{\csname tzS\k\endcsname}%
    \ifnum\r=0
      \shade[left color=blue!45!cyan, right color=yellow!80!orange] (\xs,{\yy-0.5}) rectangle ({\xs+\SL},{\yy+0.5});
    \else\ifnum\r=1
      \shade[left color=green!55!black, right color=magenta!70] (\xs,{\yy-0.5}) rectangle ({\xs+\SL},{\yy+0.5});
    \else
      \fill[pntrack] (\xs,{\yy-0.45}) rectangle ({\xs+\SL},{\yy+0.45});
    \fi\fi
    \draw[tzmute, line width=0.3pt] ({\xs+\SL/2},{\yy-1.3}) -- ({\xs+\SL/2},{\yy+1.3});
    \pgfmathtruncatemacro{\vv}{round(100*\u)}%
    \pgfmathparse{abs(\u-\up)>0.01 ? 1 : 0}%
    \ifnum\pgfmathresult=1
      \node[pn, anchor=west, text=tzaccent, font=\fontsize{4.8}{5}\selectfont\bfseries] at (\gx,\yy) {\n};
      \draw[tzaccent, line width=0.7pt] ({\xs+\SL*(\up+1)/2},\yy) -- ({\xs+\SL*(\u+1)/2},\yy);
      \draw[tzmute, line width=0.4pt, fill=white] ({\xs+\SL*(\up+1)/2},\yy) circle (1.15pt);
      \fill[tzaccent] ({\xs+\SL*(\u+1)/2},\yy) circle (1.65pt);
      \node[pn, anchor=east, text=tzaccent, font=\fontsize{4.8}{5}\selectfont\bfseries] at ({\gx+\cw-2},\yy)
        {\ifnum\vv>0 +\fi\ifnum\vv<0 -\the\numexpr-\vv\relax\else\vv\fi};
    \else
      \node[pn, anchor=west] at (\gx,\yy) {\n};
      \fill[tzink!70] ({\xs+\SL*(\u+1)/2},\yy) circle (1.35pt);
      \node[pn, anchor=east, text=tzmute] at ({\gx+\cw-2},\yy) {\ifnum\vv>0 +\fi\ifnum\vv<0 -\the\numexpr-\vv\relax\else\vv\fi};
    \fi
  }
  \pgfmathsetmacro{\Yc}{\Ybot+\FT}%
  \draw[tzline, line width=0.4pt] ({\X+3},\Yc) -- ({\X+\PW-3},\Yc);
  \node[pn, anchor=west, text=tzmute] at ({\X+3},{\Yc-\FT/2}) {+\,28};
  \pgfmathsetmacro{\chw}{(\PW-17)/4}%
  \foreach \t/\m [count=\q from 0] in {Curves/15, Mixer/6, Offsets/3, Effects/4}{
    \pgfmathsetmacro{\cx}{\X+14+\q*\chw}\pgfmathsetmacro{\cy}{\Yc-\FT/2}%
    \draw[tzline, line width=0.35pt, fill=white, rounded corners=1.5pt] (\cx,{\cy-4.2}) rectangle ({\cx+\chw-2},{\cy+4.2});
    \begin{scope}[shift={({\cx+1.6},{\cy-2.9})}, x=5.8pt, y=5.8pt]
      \ifcase\q
        \draw[pntrack, line width=0.3pt] (0,0) rectangle (1,1);
        \draw[slR, line width=0.35pt] plot coordinates {\tzCR};
        \draw[slG, line width=0.35pt] plot coordinates {\tzCG};
        \draw[slB, line width=0.35pt] plot coordinates {\tzCB};
      \or
        \foreach \cc [count=\mm from 0] in {red!75, orange, yellow!85!orange, green!60!black, cyan!70!blue, magenta!70}{
          \fill[\cc] ({0.17+mod(\mm,3)*0.33},{0.75-int(\mm/3)*0.5}) circle (0.14);}
      \or
        \fill[red!70] (0.05,0.1) rectangle (0.3,0.65); \fill[green!55!black] (0.375,0.1) rectangle (0.625,0.9);
        \fill[blue!65!cyan] (0.7,0.1) rectangle (0.95,0.45);
      \or
        \shade[inner color=white, outer color=tzink!75] (0,0.05) rectangle (1,0.95);
      \fi
    \end{scope}
    \node[pn, anchor=west, font=\fontsize{4.4}{4.6}\selectfont] at ({\cx+8.6},\cy) {\t\ \textcolor{tzmute}{\m}};
  }
  \node[hd, anchor=base west, text=tzaccent] at (\Xi,{\Yb+3}) {+\,\tzTweakLabel};
  \draw[arr] ({\X+\PW+2},{\Yb-\IHt/2}) -- ({\Xi-2},{\Yb-\IHt/2});
  \node[anchor=north west] at (\Xi,\Yb) {\includegraphics[width=\IWd pt, height=\IHt pt]{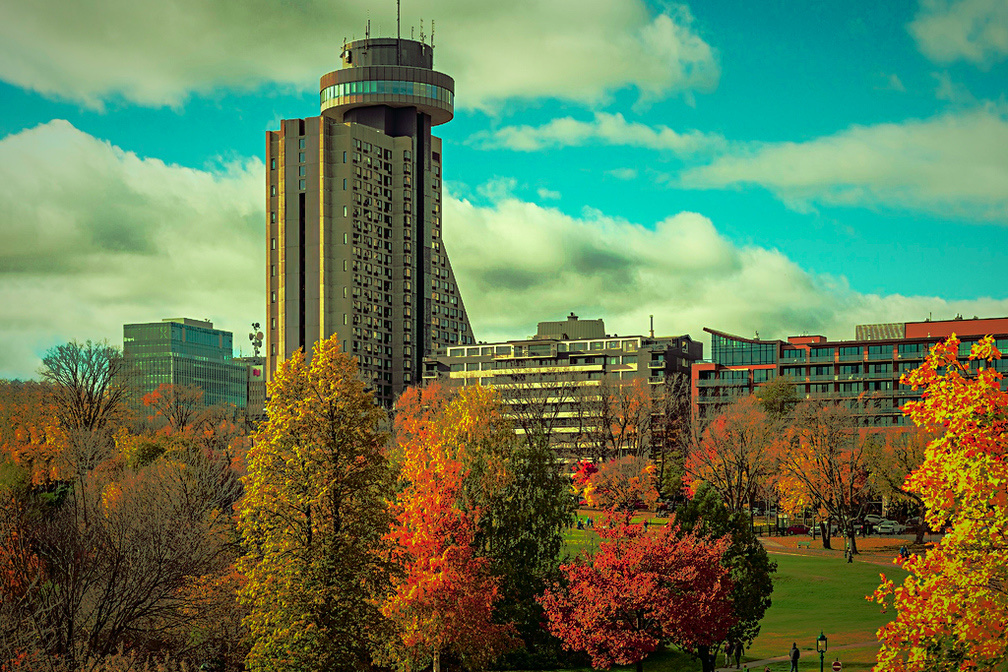}};
  \draw[tzaccent, line width=1.5pt] (\Xi,\Yb) rectangle ({\Xi+\IWd},{\Yb-\IHt});
  \pgfmathsetmacro{\ky}{\Yb-\IHt-7}%
  \draw[tzmute, line width=0.4pt] ({\Xi+2},\ky) circle (1.15pt);
  \node[font=\tiny, text=tzmute, anchor=west] at ({\Xi+5},\ky) {predicted};
  \fill[tzaccent] ({\Xi+2},{\ky-6}) circle (1.5pt);
  \node[font=\tiny, text=tzmute, anchor=west] at ({\Xi+5},{\ky-6}) {changed by the user};
\end{tikzpicture}}}%
\ifx\@captype\@undefined
  \begin{figure*}[ht!]\centering\tzPicture\caption{\tzCaption}\label{\tzLabel}\end{figure*}%
\else
  \noindent\tzPicture\par
  \captionof{figure}{\tzCaption}\label{\tzLabel}%

\fi
\makeatother
\endgroup

\end{center}
\vspace{0.15em}%
}]

\begin{abstract}
Instruction-based generative editors can give a photo almost any look from a text prompt or a reference image, but because they regenerate every pixel, they often distort textures and alter objects. Parametric tools such as Lightroom preserve the content by design, yet translating a desired look into their low-level controls takes expertise and time. Observing that generative editors already know how a look should appear, we introduce \textbf{SlideIt}, a method that translates their edits into 40 standard, resolution-independent photo-editing controls. SlideIt is trained only on the outputs of a generative editor through differentiable editing operations, without any ground-truth parameters. At inference, it turns a text prompt or a reference image into editable parameters, whose overall strength is set with a single slider while every individual control remains accessible. On a benchmark of 145 looks and over 60k image pairs, SlideIt outperforms existing color style transfer methods and approaches the style adherence of generative editors while preserving image structure much better.
Code and data will be available upon acceptance.

\end{abstract}    
\section{Introduction}
\label{sec:intro}

Stylizing a photo to achieve a target aesthetic, such as a warm golden-hour glow or a cinematic teal-and-orange palette, is a fundamental yet challenging task. Professional software like Lightroom~\cite{lightroom} provides fine-grained parametric controls (\eg, exposure, tone curves, color mixing), but mapping high-level concepts like ``cold winter day'' or ``Blade Runner 2049'' to these parameters requires deep expertise and tedious manual tuning. Conversely, instruction-based generative editors~\cite{flux2, flux3, qwenimage, nanobanana} render such edits trivially via plain language prompts. However, because these models regenerate every pixel, they frequently alter object geometry, distort textures, or repaint faces and text, producing an entirely new image rather than a faithful edit (Fig.~\ref{fig:teaser}).

Color style transfer bridges these two extremes, but at the cost of fine-grained control. Rather than regenerating the image, these methods extract a target aesthetic from a reference image~\cite{deeppreset,neuralpreset} or text prompt~\cite{cliptone,acetone,instantretouch} and apply it via content-preserving transformations, such as tone curves~\cite{curl,namedcurves,namedcurvesplus}, 3D LUTs~\cite{adaint,acetone}, or native editing parameters~\cite{deeppreset,jarvisart}. However, because each input-style pair produces a fixed result, users cannot attenuate or fine-tune the edit without starting over. Ideally, an aesthetic edit should offer intuitive, single-slider intensity scaling while keeping all underlying parameters fully accessible for manual refinement.

We bridge this gap by leveraging the key observation that generative editors already understand how a target look should appear. Building on this insight, we introduce SlideIt, a framework that maps an input photo and a reference target (whether specified via text prompts or reference images) to $40$ standard, differentiable, and resolution-independent retouching controls, including exposure, contrast, tone curves, color mixing, and vignette. During training, SlideIt optimizes these controls to match the outputs of a generative editor~\cite{flux2}, eliminating the need for ground-truth parameter values. At inference, the model outputs the set of explicit parameters, alongside a single slider for overall strength control. 

Admittedly, parametric controls cannot reproduce a generative edit with pixel-perfect fidelity. However, this constraint is precisely what makes our approach advantageous. First, content is preserved by construction, as no artificial objects or textures can be introduced.  Second, our pipeline scales efficiently to high resolutions: parameter prediction operates on a downsampled proxy, requiring the generative editor to produce only a low-resolution reference before applying the learned parameters directly to the full-resolution image at minimal computational cost. Third, the result remains fully interactive and interpretable, providing non-experts with intuitive single-slider control while equipping experts with familiar parameters they can manually refine.

To build our framework, we construct a dataset comprising 3,370 photos edited into 145 looks via FLUX.2~\cite{flux2}. We reserve 20 looks and a separate 230 image set from a different dataset for testing, resulting in roughly 59k training pairs and over 1k test pairs. SlideIt outperforms prior color style transfer baselines, approaching the look adherence of generative editors while preserving original image structure far more effectively, running at full resolution in less than 100 milliseconds.

\noindent In summary, our key contributions are as follows:
\begin{itemize}
    \item We introduce SlideIt, a framework designed to reproduce a target style specified by a text prompt or reference image. It maps the style to a compact set of standard, differentiable, and resolution-independent retouching parameters, enabling interpretable edits that leave the original content untouched.
    \item We show that scaling the parameter vector yields a global strength slider for gradual and monotonic adjustments, while preserving full, independent control over each parameter for fine-grained manual refinement.
    \item We construct a dataset and evaluation protocol that span 145 distinct looks and over 60k image pairs, featuring an unseen-look split to rigorously evaluate both look adherence and content preservation.
\end{itemize}

\section{Related Work}
\label{sec:related}
\begin{figure*}[t]
  \centering
  \input{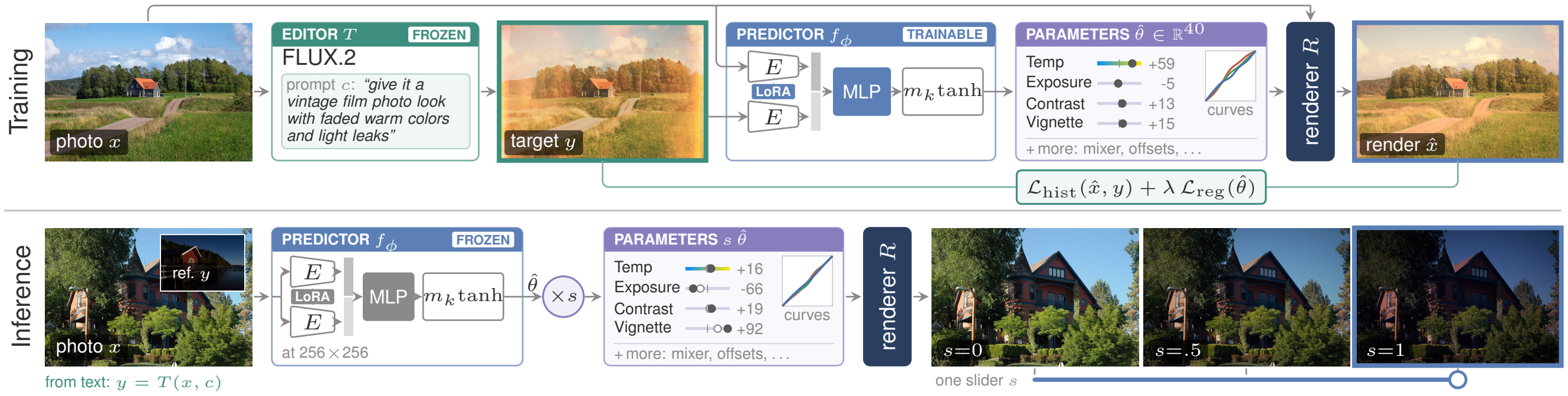}   %
  \caption{\textbf{SlideIt overview.}
\textbf{Training:} a generative editor $T$ (FLUX.2-Klein) turns photo $x$ into a target $y$ for prompt $c$;
the predictor $f_\phi$ (shared SigLIP~2 encoder with LoRA, MLP) maps $(x,y)$ to 40 bounded editing parameters
$\hat\theta$, which the differentiable renderer $R$ applies to $x$, supervised by
$\mathcal{L}_{\mathrm{hist}}(\hat{x},y)+\lambda\mathcal{L}_{\mathrm{reg}}(\hat\theta)$.
Being a global edit, $\hat{x}$ follows the look of $y$ but not its content changes.
\textbf{Inference:} $f_\phi$ predicts $\hat\theta$ from $x$ and a reference $y$ (or $T(x,c)$ for text) at
$256{\times}256$, and $R$ renders at full resolution; a single slider scales all parameters by $s$ ($s{=}0$
returns $x$). Only some of the 40 parameters are shown.}
  \label{fig:method}
\end{figure*}

\paragraph{Color transfer.}
Early color transfer methods match the color statistics of the input to those of a reference image~\cite{reinhard,pitie}. Photorealistic style transfer later extended this idea to deep features~\cite{photowct}, but required a smoothing post-process to suppress artifacts. WCT2~\cite{wct2} removed this step with wavelet-based pooling, and PhotoNAS~\cite{photonas} with a lightweight autoencoder pruned by neural architecture search.
D-LUT~\cite{D-LUT} revisits statistics matching by fitting a 3D LUT to the reference color distribution. Learned methods make the transform compact and image-adaptive. A body of works predicts color mappings~\cite{neuralpreset} or look-up tables~\cite{salut,petal,canoncgt}, while others learn flow-based mappings between color distributions~\cite{modflows,colorfm}. Some methods take the style from a before/after pair rather than a single reference~\cite{inretouch,refretouch}, and more recent ones predict the transform from a text prompt~\cite{cliptone,acetone}. Deep Preset~\cite{deeppreset} is the closest to our approach, as it also predicts the settings of a Lightroom-like preset. These settings, however, are only an auxiliary output supervised with ground-truth presets, and the stylized image is produced by the network itself. VeraRetouch~\cite{veraretouch} uses a differentiable retouching renderer, but through learned latents rather than interpretable parameters, supervised with Lightroom-rendered data. Thus, the transform these methods produce is fitted to a specific input--reference pair and cannot be reused as a style on other images. Moreover, none of them expresses it in terms of familiar, editable controls.

\vspace{-4mm}
\paragraph{Image enhancement.}
Learned enhancement methods, mostly trained on  MIT-Adobe FiveK~\cite{fivek}, predict efficient, content-preserving transforms such as bilateral grids~\cite{hdrnet} or image-adaptive 3D LUTs~\cite{3dlut,adaint,seplut}. 
White-box methods instead predict the parameters of interpretable operations, such as standard filters~\cite{exposure}, local parametric filters~\cite{deeplpf}, neural operators with editable strengths~\cite{neurop} or color-naming-based tone curves~\cite{namedcurves,namedcurvesplus}. DiffRetouch~\cite{diffretouch} similarly exposes a few adjustable attributes on top of a diffusion model. All of them, however, learn a single target look, and user control is limited to a small set of low-level adjustments.
Language-driven methods relax this limitation by planning sequences of editing operations with multimodal LLMs, either from their own operation library~\cite{monetgpt} or by controlling Lightroom directly~\cite{jarvisart}, while PerTouch~\cite{pertouch} renders semantic parameter maps with a diffusion model. These approaches are flexible but slow, since they rely on multi-step reasoning or diffusion sampling, and each instruction yields a single fixed edit. We keep the white-box representation but predict it in a single forward pass from a text prompt or a reference image. Because our controls are learned from generative edits rather than expert annotations, the look is not tied to a single expert, and a single slider sets its strength.

\vspace{-4mm}
\paragraph{Generative editing.}
Instruction-based generative editors~\cite{ip2p,fluxkontext,flux2,flux3,qwenimage,nanobanana} can realize almost any look, but they regenerate the image, so objects, textures or faces may change. They are also expensive at high resolution, and their output has no editable parameters. Two recent works distill these editors into content-preserving representations. InstantRetouch~\cite{instantretouch} distills a diffusion editor into a text-driven bilateral grid through variational score distillation, which requires access to the editor's denoiser and therefore excludes closed models. Hist2Style~\cite{hist2style} learns a bilateral grid conditioned on a color histogram from the outputs of FLUX.1 Kontext~\cite{fluxkontext}, and its controls are limited to manipulating the guiding histogram. Both methods output a grid that cannot be read or edited as standard operations. In contrast, we distill these editors from their outputs alone, which also works with closed models, into standard retouching controls conditioned on either text or a reference image within a single model.

\section{Methodology}
\label{sec:method}

Our goal is to change the aesthetic look of a photograph, such as its colors, tones and overall mood, without altering its content. The user specifies the target look either with a text prompt (\eg ``give the photo a warm sunset glow'') or with a reference image that exhibits it. Rather than returning a single fixed result, our method exposes the edit at two levels. A single slider scales the strength of the whole look, while the individual retouching controls behind it remain available for fine-grained adjustments.

To this end, given a photo and a target look, we predict a vector of $K = 40$ photo-editing parameters, $\theta \in \mathbb{R}^{K}$, of the kind found in professional editing tools, such as exposure, contrast, tone curves or vignetting. Applying $\theta$ to an input photo $x$ yields the edited image $\hat{x}=R(x, \theta)$, where $R$ denotes our differentiable rendering pipeline (\cref{sec:params}). Setting all parameters to zero leaves the photo unchanged, $R(x, \mathbf{0}) = x$, so scaling $\theta$ moves the result continuously from the original photo to the full edit. Because $R$ only applies parametric retouching operations, objects and textures are never introduced or removed, and since these operations do not depend on the image size, parameters predicted at low resolution apply directly to the full-resolution photo.

We unify both kinds of guidance by representing the target look as an image $y$. In reference mode, $y$ is the reference image provided by the user. In text mode, an instruction-based generative editor $T$ turns the prompt $c$ into an edited version of the photo, $y = T(x, c)$. The editor thus only serves as a guide for the look, since the final image is always obtained by retouching $x$, and its structural distortions never reach the output. Given the photo $x$ and the target image $y$, the predictor $f_\phi$ estimates the parameters and the corresponding edit,
\begin{equation}
    \hat{\theta} = f_\phi(x, y), \qquad \hat{x} = R(x, \hat{\theta}).
    \label{eq:parm_net}
\end{equation}

Finally, a single slider $s \in [0, 1]$ sets the strength of the whole look by scaling all predicted parameters jointly, $\hat{x}_s = R(x, s\,\hat{\theta})$, so that $s=0$ recovers the input photo and $s=1$ gives the full edit.

\cref{fig:method} illustrates the complete pipeline. \Cref{sec:dataset} describes how we build the training data with a generative editor, \cref{sec:params} defines the retouching parameters, \cref{sec:predictor} presents the predictor and the strength slider, and \cref{sec:loss} details the training losses.

\subsection{Dataset}
\label{sec:dataset}

Existing retouching methods learn from expert-edited datasets~\cite{fivek,liang2021ppr10k}, preset or LUT collections~\cite{deeppreset,veraretouch,acetone}, or CLIP-guided objectives~\cite{neuralpreset,cliptone}, which cover only a narrow range of looks. Generative editors close this gap, as they can render almost any look on demand.
Hist2Style~\cite{hist2style} trains on generative edits, but learns a bilateral grid conditioned on their histograms. We instead translate these edits into standard retouching controls, conditioned on text or a reference image, which can be scaled with a single slider or adjusted one by one.

We collect base images from the DIV2K and Flickr2K datasets~\cite{Div2k, Flickr2k}, using 3,370 high-resolution photos that cover a wide variety of scenes. We pair them with 145 curated styles described by text prompts, covering diverse categories such as times of day, mood, and well-known cinematic genres. Of these, 125 styles are used for training, and the remaining 20 are held out for evaluation. To maintain a balanced dataset without generating every image in every style, each style contains several hundred examples, yielding approximately 59k training pairs of original and edited images. For reference mode, any other image  with the desired target style can serve as the visual reference $y$.

We generate the edited target images using FLUX.2-Klein 4B~\cite{flux2}. The prompts follow a standardized template that instructs the model to edit the image according to the target style, directing it to adjust only the color and the lighting without adding, moving, or removing elements.

For the evaluation set, to fairly assess generalization, we collect base images from a separate high-resolution dataset, LSDIR~\cite{LSDIR}. We randomly select 230 color images, skipping grayscale photos, and generate edited versions of each in five styles randomly selected from the 20 held-out styles, yielding 1,150 image pairs.

\subsection{Photo-editing parameter selection}
\label{sec:params}

Our renderer $R(x, \theta)$ applies a sequence of standard photo-editing operations in a fixed order, each designed around four properties. First, a zero parameter leaves the image unchanged, so that $R(x, \mathbf{0}) = x$. Second, every operation is differentiable with respect to both its parameters and its input image, since the gradient for an early operation must flow through all the operations that follow it. Intermediate values are never clipped, which would zero these gradients, and only the final output is clamped to $[0,1]$. Third, no operation moves pixels or synthesizes new content. Most operations adjust tone and color pointwise, while the few spatial ones, namely the graduated filter, the radial vignette, and clarity and texture, only modulate brightness or the strength of existing detail. Finally, no operation depends on the image size, as spatial ones such as vignetting are defined in normalized coordinates, so the same $\theta$ produces the same look at any resolution.

To construct our parameter set $\theta$, we begin with the twelve foundational controls modeled after those of Adobe Lightroom Basic panel~\cite{lightroom}: temperature, tint, exposure, contrast, highlights, shadows, whites, blacks, saturation, vibrance, clarity, and texture. However, because these basic controls largely operate globally across color channels, they cannot capture complex stylizations such as luminance-dependent color grading or channel-specific color casts. We therefore supplement them with five additional traditional color-grading operation groups: per-channel RGB tone curves (defined by five control points each), a channel mixer (specified by its six off-diagonal weights), per-channel color offsets, a spatial graduated filter (three parameters), and a radial vignette, enabling a broader range of expressive edits. In total, this parameterization yields $K=40$ parameters.

\subsection{Parameter Prediction}
\label{sec:predictor}
We supervise the rendered image $\hat{x} = R(x,\hat{\theta})$ rather than the parameters, so any look produced by a generative editor can serve as training data without parameter annotations. Since the network can only reproduce what the renderer expresses, structural changes and hallucinated textures in $y$ are filtered out by construction.

The predictor $f_\phi$ of \cref{eq:parm_net} builds on SigLIP 2~\cite{tschannen2025siglip2}. We keep the backbone frozen and fine-tune it with Low-Rank Adaptation (LoRA)~\cite{hu2022lora} modules in the query, key, value and output projections of every attention block. The resulting encoder $E$ is shared between the photo $x$ and the target edit $y$, both resized to $256 \times 256$, and maps each of them to a 768-dimensional feature vector. The two vectors are concatenated and passed through a lightweight two-layer MLP ($1536 \rightarrow 256 \rightarrow K$, with ReLU) that produces the raw outputs
\begin{equation}
    \mathbf{r} = \mathrm{MLP}\big([\,E(x)\,;\,E(y)\,]\big),
    \label{eq:predictor_pre}
\end{equation}
where $\mathbf{r} \in \mathbb{R}^K$. Finally, this output is passed through a $\tanh$ activation to map values into $[-1,1]$. The prediction of each parameter $\hat{\theta}_k$ is then scaled by $m_k$ to enforce its valid dynamic range $[-m_k, m_k]$:
\begin{equation}
 \hat{\theta}_k = m_k \tanh(r_k),
    \label{eq:predictor}
\end{equation}
where $m_k$ denotes the maximum allowable magnitude for parameter $k$. 

\paragraph{Single slider control.}
To provide intuitive, continuous control over the edit magnitude, we introduce a global intensity slider $s \in [0, 1]$. Given the predicted parameters $\hat{\theta}$, we obtain the parameters at strength $s$ by scaling each one linearly. Mathematically:
\begin{equation}
    \theta_k(s) = s \cdot \hat{\theta}_k.
\end{equation}
In this way, we keep the boundary constraints: setting $s=0$ yields the unedited base image ($\theta(0) = \mathbf{0}$), whereas $s=1$ recovers the full target edit ($\theta(1) = \hat{\theta}$). We also experimented with non-linear blending, but observed no noticeable improvement.

\subsection{Training losses} 
\label{sec:loss}

We use a global color loss together with a regularization loss on the number of parameters used. 

\textbf{{Global color loss:}} The global color loss is computed between the rendered output $\hat{x} = R(x, \hat{\theta})$ and the target edit $y$. Because visual aesthetic and style are predominantly characterized by tone and color distributions, we construct our loss in the CIELAB color space, which approximately correlates with human perceptual color differences. Specifically, for each channel $c \in \{L^*, a^*, b^*\}$, we compute a differentiable soft normalized histogram $h_c$ with 96 bins using Gaussian kernels of standard deviation equal to the bin width. This histogram is intended to capture the overall aesthetic style of an image. The soft histograms of $\hat{x}$ and $y$ are then compared using the Bhattacharyya coefficient loss:
\begin{equation}
    \mathcal{L}_{\text{hist}} = \frac{1}{3} \sum_{c} \left(1 - \sum_{b} \sqrt{h_c^{b}(\hat{x})\, h_c^{b}(y)}\right),
    \label{eq:loss_hist}
\end{equation}

where $b$ indexes the histogram bins. %
Since this term ignores where each color appears, it is robust to geometric and textural differences between $\hat{x}$ and $y$.

\textbf{{Regularization loss:}} Since different parameter combinations can generate visually similar rendered images, %
we favor sparse solutions, which are easier to understand and adjust, through an $\ell_1$ penalty on the predicted parameters normalized by their range $m_k$
, thus enforcing that most parameters are 0 or very close to 0 (i.e., technically unused):

\begin{equation}
    \mathcal{L}_{\text{reg}} = \left\| \frac{\hat{\theta}_k}{m_k} \right\|_{1}.
    \label{eq:loss_reg}
\end{equation}

Our final loss is:
\begin{equation}
    \mathcal{L}_{\text{final}} = \mathcal{L}_{\text{hist}} + \lambda \cdot \mathcal{L}_{\text{reg}},
    \label{eq:loss_total}
\end{equation}
\noindent where $\lambda=0.2$ throughout the paper unless stated otherwise.

Importantly, although the predictor is trained only in pairs aligned, where the reference $y$ is an edited version of the input $x$, it can accept at inference a reference image of a completely different scene. This is because the histogram loss compares color distributions regardless of spatial location, and the encoder summarizes each image into a global feature vector.
The model thus learns to extract the overall look of the reference image rather than relying on pixel-wise correspondence with the input.

\section{Experiments}
\label{sec:exp}
\paragraph{Implementation details}

We train our predictor with the Adam optimizer~\cite{kingma2014adam} using separate learning rates of $10^{-3}$ for the MLP head and $10^{-4}$ for the LoRA weights (rank 16). 
We use $256\times256$ resolution inputs  with a batch size of 64,  and train for 15 epochs ($\approx$14\,k iterations). 
We validate performance after every epoch and retain the checkpoint achieving the lowest validation loss. 
Training takes approximately 2.2\,hours on a single NVIDIA L40S GPU.

\vspace{-2mm}
\paragraph{Competing methods}
We compare our approach against several state-of-the-art image editing methods, including FLUX.2-Klein 4B~\cite{flux2}, FLUX3-Klein 5.6B~\cite{flux3}, and Qwen-Image-Edit-2511~\cite{qwenimage}. We also compare against existing color transfer methods with publicly available code and pretrained weights: PhotoNAS~\cite{photonas}, SA-LUT~\cite{salut}, Deep Preset~\cite{deeppreset}, D-LUT~\cite{D-LUT},  ModFlows~\cite{modflows}, ColorFM~\cite{colorfm}, PETAL~\cite{petal}, CanonCGT~\cite{canoncgt}; and with VLM-based retouching methods such as AceTone~\cite{acetone}, and VeraRetouch~\cite{veraretouch}.
\vspace{-2mm}
\ifdefined\mainTabBox\else\newsavebox{\mainTabBox}%
  \newlength{\mainTabW}\newlength{\mainTabH}\fi
\providecolor{slideitbg}{HTML}{F9EEE9}%
\begin{table*}[t]
  \caption{\textbf{Reference-based color editing on LSDIR} ($n{=}1{,}150$ pairs, 20 styles unseen during training). Each input is paired with a reference showing a \emph{different} photo, so the look must be transferred across scenes. Overall scores combine content preservation and edit fidelity (\cref{sec:setup}). Best in \textbf{bold}, second \underline{underlined}. Right: content preservation (SSIM) \vs color distance to the reference (MS-SWD); the ideal method sits at $\star$.}
  \label{tab:main_ref}
  \centering
  \sbox{\mainTabBox}{%
    \footnotesize
    \setlength{\tabcolsep}{3.2pt}%
    \setlength{\aboverulesep}{0.3ex}\setlength{\belowrulesep}{0.3ex}%
    \begin{tabular}{@{}lcccccc@{}}
      \toprule
      & \multicolumn{2}{c}{Overall} & \multicolumn{2}{c}{Content Preservation} & \multicolumn{2}{c}{Edit Fidelity} \\
      \cmidrule(lr){2-3} \cmidrule(lr){4-5} \cmidrule(l){6-7}
      Method & Trad.$\uparrow$ & VQA$\uparrow$ & SSIM$\uparrow$ & VQA-id$\downarrow$ & MS-SWD$\downarrow$ & VQA-edit$\uparrow$ \\
      \midrule
      \textcolor{gray}{Input (no edit)} & \textcolor{gray}{.000} & \textcolor{gray}{.008} & \textcolor{gray}{1.000} & \textcolor{gray}{.000} & \textcolor{gray}{18.99} & \textcolor{gray}{.008} \\
      \midrule  %
      FLUX.2-Klein~\cite{flux2} & .212 & .243 & .828 & .322 & 14.14 & .358 \\
      FLUX 3 Klein~\cite{flux3} & .462 & .737 & .776 & .016 & 7.69 & .749 \\
      Qwen-Image-Edit~\cite{qwenimage} & .155 & .198 & .659 & .190 & 14.52 & .270 \\
      \midrule  %
      AceTone~\cite{acetone} & .165 & .212 & \textbf{.997} & \underline{.002} & 15.84 & .213 \\
      VeraRetouch~\cite{veraretouch} & .095 & .123 & .973 & .040 & 17.14 & .127 \\
      \midrule  %
      PhotoNAS~\cite{photonas} & .629 & .643 & .873 & .076 & 5.32 & .692 \\
      SA-LUT~\cite{salut} & .280 & .429 & .980 & .023 & 13.57 & .442 \\
      Deep Preset~\cite{deeppreset} & .189 & .223 & .918 & .006 & 15.09 & .225 \\
      D-LUT~\cite{D-LUT} & .339 & .612 & .989 & \textbf{.001} & 12.48 & .612 \\
      ModFlows~\cite{modflows} & \underline{.807} & \underline{.765} & .965 & .014 & \underline{3.12} & \underline{.776} \\
      ColorFM-L~\cite{colorfm} & .701 & .681 & .986 & .009 & 5.49 & .686 \\
      PETAL~\cite{petal} & .580 & .659 & .992 & .004 & 7.88 & .662 \\
      CanonCGT~\cite{canoncgt} & .106 & .053 & \underline{.996} & \textbf{.001} & 16.96 & .053 \\
        \midrule
      \textbf{SlideIt (ours)} & \textbf{.824} & \textbf{.780} & .984 & .010 & \textbf{3.09} & \textbf{.788} \\
    \bottomrule
\end{tabular}%
  }%
  \setlength{\mainTabW}{\wd\mainTabBox}%
  \setlength{\mainTabH}{\dimexpr\ht\mainTabBox+\dp\mainTabBox\relax}%
  \begin{minipage}[t]{\mainTabW}
    \vspace{0pt}\centering
    \usebox{\mainTabBox}
  \end{minipage}%
  \begin{minipage}[t]{\dimexpr\textwidth-\mainTabW-12pt\relax}
    \vspace{0pt}\centering
    \includegraphics[width=\linewidth,height=\mainTabH,keepaspectratio]{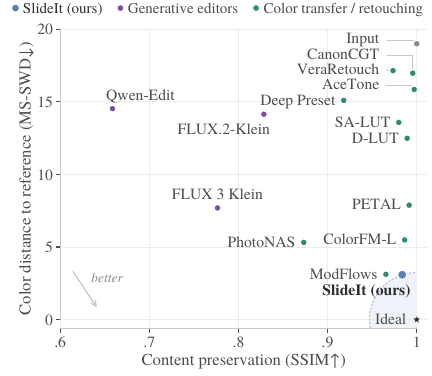}%
  \end{minipage}
\end{table*}%

\paragraph{Experimental setup}
\label{sec:setup}
We evaluate on the LSDIR test set described in \cref{sec:dataset}, which comprises 230 images, each edited in 5 of the held-out styles, for a total of 1,150 image pairs. Neither the photos nor the target styles used are seen during training. For each pair, the reference is a different LSDIR photo edited in one of the held-out styles.

Evaluating style editing requires balancing faithful application of the target look with preserving the underlying scene content. At one extreme, returning the original image preserves content perfectly; at the other, an unconstrained generative model might capture the style by completely redrawing the scene. We therefore evaluate style fidelity and content preservation separately and also consider a combined score from the normalized individual metrics.

Regarding content preservation, we compute \emph{SSIM} on the $L^*$ channel
, so that intended color changes are not penalized as structural damage.
Additionally, we use \emph{VQA-id}~\cite{unislider}, which measures the probability that Qwen3-VL-8B~\cite{qwen3-vl} detects visual discrepancies between input-output pairs. We prompt the model to check whether the edit introduces ungrounded objects, textures, lighting, or omits existing content, computing the metric directly from the first token's logit for a ``yes'' response.

To measure edit fidelity, we compute \emph{MS-SWD}~\cite{MS-SWD}
, a multi-scale sliced Wasserstein distance between color distributions that needs no spatial alignment with the reference. Additionally, we introduce \emph{VQA-edit}, which follows the same approach as \emph{VQA-id} but evaluates whether the specific edit has been successfully applied to the input image. We prompt the model to assess whether the edited image reflects the requested modification, providing a brief description of the desired appearance using the same prompt employed to generate the reference image. As with \emph{VQA-id}, we use a yes-or-no question and compute the metric as $P(\text{Yes})/(P(\text{Yes}) + P(\text{No}))$, from the first token logits.

Finally, we aggregate content preservation and edit fidelity into two overall composite scores: one combining the VQA-based metrics ($\mathrm{Over}_{\mathrm{VQA}}$) and another combining the traditional metrics ($\mathrm{Over}_{\mathrm{Trad}}$). To map all metrics to $[0,1]$ where higher is better, we normalize $\mathrm{MS{-}SWD}$ relative to the unedited input image ($\mathrm{MS{-}SWD}_{\mathrm{input}}$) and invert metrics where lower values denote lower discrepancy. The overall scores are defined as:
\begin{align}\mathrm{Over}_{\mathrm{VQA}} &= \mathrm{VQA\text{-}edit} \cdot (1 - \mathrm{VQA\text{-}id}), \nonumber \\
\mathrm{Over}_{\mathrm{Trad}} &= \mathrm{SSIM} \cdot \left(1 - \frac{\mathrm{MS{-}SWD}}{\mathrm{MS{-}SWD}_{\mathrm{input}}}\right).\end{align}

\paragraph{Quantitative results}
\Cref{tab:main_ref} presents the results for all methods evaluated on our test set. A good photorealistic style transfer method must apply the requested look while leaving the original image content unchanged, yet most baselines sacrifice one for the other. On one hand, generative editors match the reference style well, but their structural similarity is the lowest in the table. It is important to note the positive score of FLUX~3's on \emph{VQA-id}. This shows a limitation of the VLM judge, as it accepts the outputs as the same scene, while SSIM reveals that the pixels have been regenerated. It is also worth noting that, given two input images, generative editors sometimes also copy content from the reference, notably FLUX.2-Klein and Qwen-Image-Edit. 

On the other hand, VLM-based retouching methods (AceTone, VeraRetouch) and most color and style transfer baselines exhibit the opposite problem. They preserve scene structure almost perfectly, but largely because they alter the image very little: their \emph{MS-SWD} to the reference stays high and close to that of the unedited input, while low \emph{VQA-edit} scores confirm that the look is often not reproduced.

Among the competing methods, ModFlows and ColorFM-L achieve results closest to our approach. Specifically, our method outperforms ModFlows on both edit fidelity ($3.09$ \vs $3.12$ \emph{MS-SWD}) and content preservation ($0.984$ \vs $0.965$ SSIM; $0.010$ \vs $0.014$ \emph{VQA-id}). Against ColorFM-L, our approach preserves content at a comparable level ($0.984$ \vs $0.986$ SSIM) while delivering substantially higher edit fidelity ($3.09$ \vs $5.49$ \emph{MS-SWD}). 

\newcommand{\qualdir}{fig/qual_rows}

\newlength{\qualpx}
\newcommand{\qualrow}[1]{%
  \begin{tikzpicture}[x=\qualpx,y=\qualpx]
    \node[inner sep=0pt, anchor=south west] at (0,0) {\includegraphics[width=8134\qualpx]{\qualdir/#1.jpg}};
  \end{tikzpicture}\\[0.12em]}
\newcommand{\qualheader}{%
  \begin{tikzpicture}[x=\qualpx,y=1pt]
    \useasboundingbox (0,0) rectangle (8134,12);
    \foreach \i/\n in {0/Input,1/Reference,2/{\textcolor{slAccent}{\textbf{Ours}}},3/ModFlows,4/ColorFM-L,5/PhotoNAS,6/PETAL,7/AceTone}{
      \node[phlabel] at ({1018*\i+504},6) {\n};
    }
  \end{tikzpicture}\\[0.1em]}

\begin{figure*}[t]
  \centering
  \setlength{\parindent}{0pt}
  \setlength{\qualpx}{\dimexpr\linewidth/8134\relax}
  \qualheader
  \qualrow{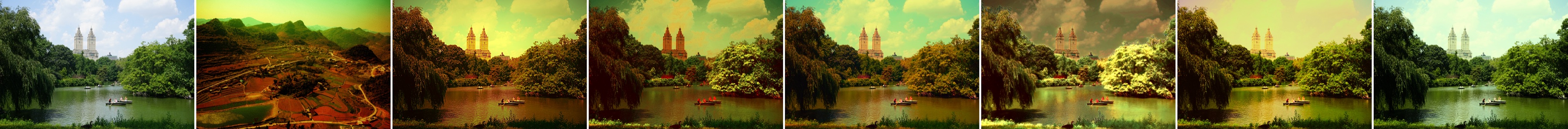}
  \qualrow{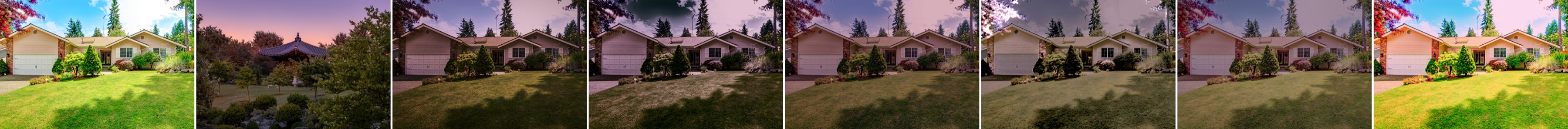}
  \qualrow{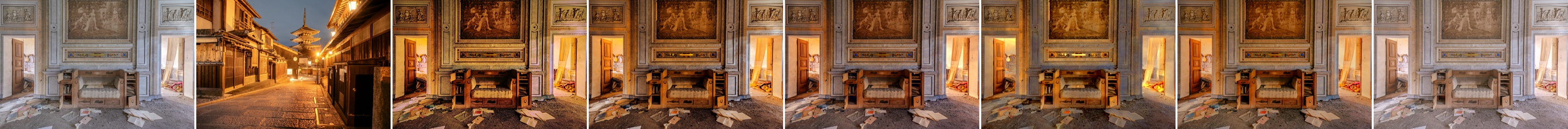}
    \vspace{-1mm}
  \caption{\textbf{Qualitative comparison in reference mode.}
    Each row transfers the look of a reference image to an input photo from LSDIR~\cite{LSDIR}. The reference
    is a different photo, and its look is never seen during training. We compare against color/style transfer methods: ModFlows~\cite{modflows}, ColorFM-L~\cite{colorfm},
    PhotoNAS~\cite{photonas}, PETAL~\cite{petal} and AceTone~\cite{acetone}.
    SlideIt follows the reference colors most closely without altering the content.}
  \label{fig:qualitative}
  \vspace{-4mm}
\end{figure*}

Our method also achieves the highest score on both overall metrics, and the trade-off plot in \cref{tab:main_ref} (right) places it closest to the ideal corner, with ModFlows and ColorFM-L as its nearest competitors.

Beyond the scores, our method has a crucial advantage over these two methods. While they only output an edited image, SlideIt outputs the set of parameters of an interpretable editing pipeline that users can later inspect and adjust. This is particularly important since quantitative metrics cannot capture the exact look a particular user has in mind; a reference image or prompt only describes the target approximately. Thus, our method not only gets as close as possible to the desired look automatically according to the metrics, it additionally provides users with the flexibility to perform final manual adjustments.

\begin{figure*}[t]
  \centering
  \def\ctlDir{fig/fig_control}%
  \def\ctlRowA{ui007-london-sunrise-ur004}%
  \def\ctlRowsB{cave-forest-autumn-ur014, ui122-rainy-day-f0002835}%
  \colorlet{ctlaccent}{slAccent}%
  \colorlet{ctlink}{slInk}\colorlet{ctlmute}{slMute}\colorlet{ctlline}{slLine}%
  \sffamily
  \begin{tikzpicture}[x=1pt, y=1pt, every node/.style={inner sep=0pt, text=ctlink},
      hdr/.style={font=\footnotesize, anchor=base}, sub/.style={font=\scriptsize, text=ctlmute, anchor=base},
      arr/.style={-stealth, line width=0.5pt, draw=ctlmute}]
    \pgfmathsetmacro{\TW}{\textwidth}%
    \pgfmathsetmacro{\IW}{66}\pgfmathsetmacro{\IH}{\IW*2/3}\pgfmathsetmacro{\G}{9}\pgfmathsetmacro{\g}{4}%
    \pgfmathsetmacro{\PW}{(\TW-4*\IW-4*\G-2*\g)/3}%
    \pgfmathsetmacro{\Xo}{\IW+\G}\pgfmathsetmacro{\Xp}{2*(\IW+\G)}\pgfmathsetmacro{\Xpa}{\Xp+\PW+\G}%
    \pgfmathsetmacro{\Xra}{\Xpa+\PW+\g}\pgfmathsetmacro{\Xpb}{\Xra+\IW+\G}\pgfmathsetmacro{\Xrb}{\Xpb+\PW+\g}%
    \pgfmathsetmacro{\Yt}{-27}%
    \node[font=\footnotesize, anchor=north west] at (0,0) {(a)\ Refining individual controls};
    \node[hdr] at ({\IW/2},{\Yt+4}) {Input};
    \node[hdr] at ({\Xo+\IW/2},{\Yt+4}) {SlideIt};
    \node[hdr] at ({\Xp+\PW/2},{\Yt+12}) {Controls};  \node[sub] at ({\Xp+\PW/2},{\Yt+4}) {predicted};
    \node[hdr] at ({(\Xpa+\Xra+\IW)/2},{\Yt+12}) {Edit A};  \node[sub] at ({(\Xpa+\Xra+\IW)/2},{\Yt+4}) {warmer};
    \node[hdr] at ({(\Xpb+\Xrb+\IW)/2},{\Yt+12}) {Edit B};  \node[sub] at ({(\Xpb+\Xrb+\IW)/2},{\Yt+4}) {lift shadows, no vignette};
    \draw[ctlline, line width=0.4pt] (\Xpa,{\Yt+1.5}) -- ({\Xra+\IW},{\Yt+1.5});
    \draw[ctlline, line width=0.4pt] (\Xpb,{\Yt+1.5}) -- ({\Xrb+\IW},{\Yt+1.5});
    \foreach \x/\f in {0/input, \Xo/ours, \Xra/editA, \Xrb/editB}{
      \node[anchor=north west] at (\x,{\Yt-0.0}) {\includegraphics[width=\IW pt]{\ctlDir/\ctlRowA/\f.jpg}};
    }
    \pgfmathsetmacro{\RW}{0.38*\IW}%
    \node[anchor=south east, draw=white, line width=0.8pt] at ({\IW-2},{\Yt-\IH+2})
      {\includegraphics[width=\RW pt]{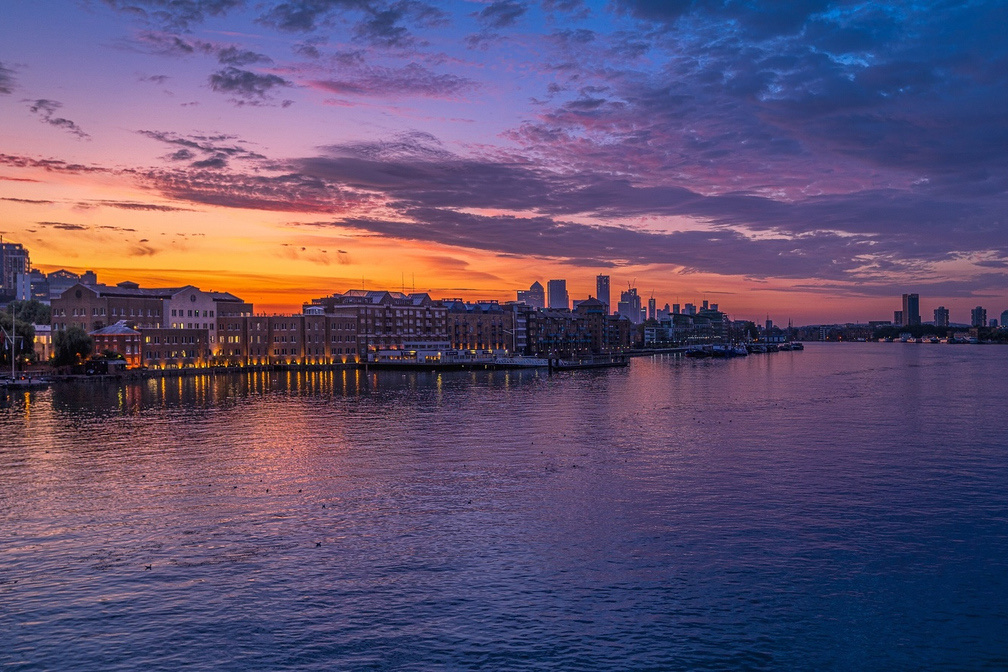}};
    \draw[arr] ({\IW+1.5},{\Yt-\IH/2}) -- ({\Xo-1.5},{\Yt-\IH/2});
    \draw[arr] ({\Xo+\IW+1.5},{\Yt-\IH/2}) -- ({\Xp-1.5},{\Yt-\IH/2});
    \draw[arr] ({\Xp+\PW+1.5},{\Yt-\IH/2}) -- ({\Xpa-1.5},{\Yt-\IH/2});
    \draw[arr, rounded corners=2pt] ({\Xp+\PW/2},{\Yt-\IH-1}) -- ({\Xp+\PW/2},{\Yt-\IH-5})
      -| ({\Xpb+\PW/2},{\Yt-\IH-1.2});
    \input{\ctlDir/\ctlRowA/controls.tex}%
    \pgfmathsetmacro{\LW}{38}\pgfmathsetmacro{\SL}{\PW-\LW-6}\pgfmathsetmacro{\RH}{(\IH-10)/5}%
    \foreach \X/\T in {\Xp/P, \Xpa/A, \Xpb/B}{
      \draw[ctlline, line width=0.4pt, rounded corners=2pt, fill=slPanel] (\X,\Yt) rectangle ({\X+\PW},{\Yt-\IH});
      \draw[ctlline, line width=0.3pt] ({\X+3},{\Yt-\IH+7.5}) -- ({\X+\PW-3},{\Yt-\IH+7.5});
      \node[font=\fontsize{5}{5.5}\selectfont, text=ctlmute, anchor=base west] at ({\X+3},{\Yt-\IH+2.4}) {+\,more: tint, mixer, \dots};
      \foreach \k/\n [count=\r from 0] in {a/Temp., b/Exposure, c/Shadows, d/Blue curve, e/Vignette}{
        \pgfmathsetmacro{\yy}{\Yt-2-(\r+0.5)*\RH}%
        \pgfmathsetmacro{\xs}{\X+\LW+3}%
        \node[font=\scriptsize, anchor=west] at ({\X+3},{\yy-0.4}) {\n};
        \pgfmathsetmacro{\u}{\csname ctl\T\k\endcsname}\pgfmathsetmacro{\up}{\csname ctlP\k\endcsname}%
        \ifnum\r=0 \shade[left color=blue!45!cyan, right color=yellow!80!orange] (\xs,{\yy-0.5}) rectangle ({\xs+\SL},{\yy+0.5});
        \else \fill[slTrack] (\xs,{\yy-0.45}) rectangle ({\xs+\SL},{\yy+0.45}); \fi
        \draw[ctlmute, line width=0.3pt] ({\xs+\SL/2},{\yy-1.4}) -- ({\xs+\SL/2},{\yy+1.4});
        \pgfmathparse{abs(\u-\up)>0.01 ? 1 : 0}%
        \ifnum\pgfmathresult=1
          \draw[ctlaccent, line width=0.7pt] ({\xs+\SL*(\up+1)/2},\yy) -- ({\xs+\SL*(\u+1)/2},\yy);
          \draw[ctlmute, line width=0.4pt, fill=white] ({\xs+\SL*(\up+1)/2},\yy) circle (1.2pt);
          \fill[ctlaccent] ({\xs+\SL*(\u+1)/2},\yy) circle (1.75pt);
        \else
          \fill[ctlink!70] ({\xs+\SL*(\u+1)/2},\yy) circle (1.45pt);
        \fi
      }
    }
    \pgfmathsetmacro{\Ysep}{\Yt-\IH-10}%
    \draw[ctlline, line width=0.4pt] (0,\Ysep) -- (\TW,\Ysep);
    \pgfmathsetmacro{\Yb}{\Ysep-5}%
    \node[font=\footnotesize, anchor=north west] at (0,\Yb) {(b)\ Single-slider strength};
    \pgfmathsetmacro{\SW}{0.645*\TW}\pgfmathsetmacro{\SC}{\SW/6.0496}\pgfmathsetmacro{\SCH}{\SC*2/3}%
    \pgfmathsetmacro{\Ys}{\Yb-27}%
    \foreach \i/\s in {0/0, 1/0.25, 2/0.5, 3/0.75, 4/1}{
      \node[font=\scriptsize, anchor=base] at ({(\i+0.5)*\SC*1.0099},{\Ys+11}) {\textit{s}\,=\,\s};
      \draw[ctlmute, line width=0.5pt] ({(\i+0.5)*\SC*1.0099},{\Ys+6.4}) -- ({(\i+0.5)*\SC*1.0099},{\Ys+8.6});
    }
    \draw[ctlaccent, line width=1.4pt, line cap=round] ({0.5*\SC*1.0099},{\Ys+4.6}) -- ({4.5*\SC*1.0099},{\Ys+4.6});
    \node[font=\scriptsize, anchor=base] at ({5.5*\SC*1.0099},{\Ys+11}) {Reference};
    \foreach \row [count=\r from 0] in \ctlRowsB {
      \node[anchor=north west] at (0,{\Ys-\r*(\SCH+3)}) {\includegraphics[width=\SW pt]{\ctlDir/\row/slider_strip.jpg}};
      \xdef\ctlNB{\r}%
    }
    \pgfmathsetmacro{\Ax}{\SW+34}\pgfmathsetmacro{\Aw}{\TW-\Ax-2}\pgfmathsetmacro{\XB}{14.6}%
    \pgfmathsetmacro{\Ah}{(\ctlNB+1)*(\SCH+3)-3-\XB}%
    \pgfmathsetmacro{\Ay}{\Ys-(\ctlNB+1)*(\SCH+3)+3+\XB}%
    \begin{axis}[at={(\Ax pt,\Ay pt)}, anchor=south west, scale only axis,
        width=\Aw pt, height=\Ah pt, xmin=0, xmax=1, ymin=0, ymax=1.05,
        xtick={0,0.25,0.5,0.75,1}, xticklabels={0,.25,.5,.75,1}, ytick={0,0.25,0.5,0.75,1}, yticklabels={,.25,.5,.75,1},
        xlabel={slider strength \textit{s}}, ylabel={score},
        every tick label/.append style={font=\scriptsize\sffamily, text=ctlink},
        xlabel near ticks, ylabel near ticks,
        xlabel style={font=\fontsize{5.5}{6}\selectfont\sffamily, text=ctlink},
        ylabel style={font=\fontsize{5.5}{6}\selectfont\sffamily, text=ctlink, yshift=5pt},
        axis line style={ctlline}, major tick style={ctlline}, grid=major, grid style={ctlline!40},
        legend style={font=\scriptsize\sffamily, at={(-0.02,1.03)}, anchor=south west, draw=none, fill=none,
                      inner sep=0pt, row sep=0pt, nodes={inner sep=1pt}},
        legend cell align=left]
      \addplot[draw=none, fill=slThird!15, forget plot] coordinates {(0,1.0) (0.1,0.9997) (0.2,0.9991) (0.3,0.9984)
        (0.4,0.9975) (0.5,0.9963) (0.6,0.9949) (0.7,0.9931) (0.8,0.9911) (0.9,0.9886) (1.0,0.9858) (1.0,0.9812)
        (0.9,0.9852) (0.8,0.9886) (0.7,0.9913) (0.6,0.9935) (0.5,0.9953) (0.4,0.9968) (0.3,0.9979) (0.2,0.9988)
        (0.1,0.9996) (0,1.0)} -- cycle;
      \addplot[slThird, line width=0.8pt, mark=*, mark size=1.1pt] coordinates {(0,1.0) (0.1,0.9996) (0.2,0.9990)
        (0.3,0.9982) (0.4,0.9971) (0.5,0.9959) (0.6,0.9942) (0.7,0.9923) (0.8,0.9899) (0.9,0.9870) (1.0,0.9837)};
      \addlegendentry{SSIM $\uparrow$}
      \addplot[draw=none, fill=ctlaccent!18, forget plot] coordinates {(0,1.0) (0.1,0.916) (0.2,0.831) (0.3,0.745)
        (0.4,0.658) (0.5,0.570) (0.6,0.482) (0.7,0.396) (0.8,0.316) (0.9,0.247) (1.0,0.200) (1.0,0.173) (0.9,0.220)
        (0.8,0.289) (0.7,0.369) (0.6,0.456) (0.5,0.545) (0.4,0.637) (0.3,0.727) (0.2,0.818) (0.1,0.909) (0,1.0)} -- cycle;
      \addplot[ctlaccent, line width=0.8pt, densely dashed, mark=square*, mark size=1.0pt, mark options={solid}]
        coordinates {(0,1.0) (0.1,0.912) (0.2,0.825) (0.3,0.737) (0.4,0.648) (0.5,0.558) (0.6,0.469) (0.7,0.383)
        (0.8,0.302) (0.9,0.233) (1.0,0.186)};
      \addlegendentry{MS-SWD\,/\,MS-SWD\textsubscript{input} $\downarrow$}
    \end{axis}
  \end{tikzpicture}%
  \caption{\textbf{Interactive control.}
  \textbf{(a)} Users refine the predicted edit (inset: reference) by adjusting individual controls (changed sliders are highlighted and the hollow marker shows the predicted value).
  \textbf{(b)} The single slider from $s{=}0$ (input) to $s{=}1$ (full edit). Right: SSIM to the input and normalized MS-SWD to the reference on 230 LSDIR pairs (shaded: 95\% bootstrap CI). Content is preserved while the distance to the reference decreases almost linearly.}
  \label{fig:control}
\end{figure*}

We further evaluate the quantitative performance of our proposed single slider. To do so, we sample $s \in \{0, 0.1, \ldots, 1\}$ on 230 LSDIR pairs and compute both SSIM against the original input for content preservation and MS-SWD against the reference for edit fidelity. Results are shown in \cref{fig:control}(b), right. We can see how  SSIM stays above 0.98 along the whole range, while normalized MS-SWD decreases almost linearly with $s$, showing that our slider has the desired behavior. We also quantify monotonicity by measuring the fraction of consecutive steps where VQA-edit decreases by more than $\tau = 0.02$. We obtain $0.032 \pm 0.010$, i.e., the look strengthens monotonically in $\sim$97\% of steps. Finally, we check for perceptual uniformity, measured as the mean of coefficients of variation of $\Delta E_{00}$ between consecutive steps
across 230 image--reference pairs from the LSDIR test set. In this case, this coefficient is $0.134 \pm 0.011$, i.e., each step of size 0.1, that expects a 10\% color difference, differs in  $\pm 1.3\%$.
\vspace{-2mm}
\paragraph{Qualitative results}
\cref{fig:qualitative} compares reference-based edits. Our model consistently reproduces the reference palette while preserving the photo's content: in the first row, it turns the sky yellow-green without losing the soft clouds and carries the reference's warm oranges and browns into the trees, water and buildings. In the second row, it matches the dim purple dusk while keeping the grass natural. ModFlows reaches similar hues but sometimes introduces over-saturated artifacts, such as the leaves on the right and the people in the canoes in the first row, or the strongly darkened sky in the second row.
ColorFM-L drifts in hue (a cyan sky instead of yellow-green) and 
PhotoNAS produces bright halos around edges and washed-out colors, with clear artifacts, while PETAL flattens the image and almost erases the clouds in the first row.
AceTone barely changes the input in all three cases, and its small changes do not always go in the right direction: in the second row, it brightens the photo even though the reference is darker.
The third row is an easier pair on which most methods give plausible results. Ours, ModFlows and ColorFM-L are closest to the reference.

Figure~\ref{fig:control} shows how our interpretable parameterization bridges automatic reference-guided editing with intuitive, human-in-the-loop control. Because our model predicts explicit editing parameters rather than directly synthesizing output pixels, the automatic prediction serves as a transparent starting point rather than a rigid, black-box result. As illustrated in Figure~\ref{fig:control}, users can selectively modify individual controls to fine-tune specific visual attributes and tailor the final appearance to their preferences, such as the temperature in the first example or the shadows and vignette in the second. When a simpler, one-dimensional adjustment is preferred, our framework also offers a single global strength slider $s \in [0, 1]$ that scales the predicted parameter displacement from the unmodified input ($s=0$) to the full predicted edit ($s=1$), allowing users to smoothly dial the overall intensity of the applied adjustment up or down (Figure~~\ref{fig:control}(b), left), which behaves uniformly (Figure~ \ref{fig:control}(b), right). Its analysis is in Quantitative results.

\vspace{-2mm}
\paragraph{User study} \label{sec:user_study}

\begin{figure}
\includegraphics[width=\columnwidth]{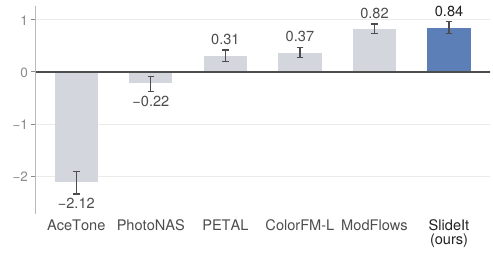}
\vspace{-7mm}
\caption{\textbf{User study.} Bradley-Terry scores from the user study with $95\%$ confidence intervals from a bootstrap. Our method ranks highest. The difference is statistically significant for all methods but ModFlows, which does not have further editing capabilities.}
\label{fig:userstudy}
\end{figure}

We also ran a two-alternative forced-choice (2AFC) user study in which 45 observers compared image edits produced by SlideIt and the five competing methods: ModFlows~\cite{modflows}, ColorFM-L~\cite{colorfm}, PhotoNAS~\cite{photonas}, AceTone~\cite{acetone}, and PETAL~\cite{petal} on 150 LSDIR photos split into six style blocks (each using a FLUX.2-generated reference). Models were chosen as they were the higher ranked ones in the quantitative experiment. Observers were shown the input, the reference image, and the outputs of the two methods (in random left/right order). 
Observers judged similarity to the reference style, rather than personal preference. The experiment started with a red-green color-vision screen and also included catch trials (comparing an edit to the unedited photo) to remove unreliable observers. We compute the Bradley-Terry scores for the 4050 comparisons obtained, with $95\%$ confidence intervals from a bootstrap. Results are shown in Figure \ref{fig:userstudy}. SlideIt is the highest ranked method, and ModFlows is the only method whose scores are not statistically distinguishable from ours. Note that, while ModFlows is an end-to-end black box, our method outputs editing parameters that the user can further fine-tune. 

\vspace{-1mm}

\paragraph{Ablations}
Full ablation results are reported in the supplementary material. (i) The L1 weight $\lambda$ controls the trade-off between parameter sparsity and edit fidelity; we find that $\lambda=0.2$ provides the best balance, with $\approx$28 out of 40 active parameters on average, a VQA-edit score of .788 and an SSIM score of .984. Weaker regularization leads to redundant edits, whereas stronger regularization reduces fidelity. (ii) For the loss function, we select the Bhattacharyya loss. 
Earth Mover's Distance gives similar results, but Bhattacharyya remains better on all measures except MS-SWD. (iii) LoRA fine-tuning is essential for effective adaptation: using a frozen SigLIP\,2 encoder increases MS-SWD from 3.09 to 7.75. Alternative backbones, including DINOv3 and MAE, perform comparably to SigLIP\,2.  (iv) Increasing the input resolution to $512\times512$ yields no noticeable gains over $256\times256$, despite requiring four times as many tokens.\linebreak (v) SlideIt does not overfit to its reference proxy: with references from Qwen-Image-Edit~\cite{qwenimage}, a different model family unseen during training, the overall scores barely change from .824/.780 to .812/.801 (Trad./VQA).

\section{Conclusion}
\label{sec:conc}
We introduced SlideIt, a method that combines the high-level stylistic guidance of generative editors with the structural preservation and interpretability of parametric photo retouching. Trained end-to-end on generative editor outputs without ground-truth parameter supervision, SlideIt maps text prompts or reference images to 40 standard, resolution-independent editing controls. Our evaluation on unseen looks shows that SlideIt achieves a better balance between edit fidelity and content preservation than existing color and style transfer baselines, while avoiding the pixel regeneration and content alterations common in direct generative editing. Crucially, because SlideIt outputs explicit retouching parameters rather than a fixed image, users can inspect the predicted edits, scale their overall intensity, or fine-tune individual sliders to match their exact intent.
\paragraph{Limitations}
While restricting edits to 40 global retouching parameters guarantees structural preservation and interactivity, it also bounds the range of achievable styles: SlideIt cannot perform spatially localized adjustments (such as selective object relighting) or synthesize non-parametric textures like heavy film grain or painterly strokes. Additionally, because our model is trained without ground-truth slider annotations, it relies entirely on pseudo-targets from a generative editor, meaning any prompt misinterpretations or aesthetic biases in that model can carry over into the predicted parameters.
\clearpage

\section*{LLM Usage Statement}
We used LLMs and other generative AI tools as follows. Claude and Gemini were used for grammar correction and to rewrite and polish parts of the manuscript. Claude also assisted with code development and proposed candidate image styles for the dataset (all generated styles and prompts were manually reviewed before use). As part of the research itself, FLUX.2-Klein generated the training and test targets, Qwen3-VL-8B serves as the evaluation judge for the VQA metrics, and Qwen-Image-Edit is used as baseline and as an alternative reference generator. The authors take full responsibility for all content of this work.

{
    \small
    \bibliographystyle{ieeenat_fullname}
    \bibliography{main}
}

\clearpage
\maketitlesupplementary
\setcounter{section}{0}\renewcommand{\thesection}{\Alph{section}}\renewcommand{\theHsection}{supp.\Alph{section}}%
\captionsetup[table]{position=top}%
\makeatletter\setlength{\@fptop}{0pt}\setlength{\@dblfptop}{0pt}\makeatother%

\noindent This supplementary material presents the following sections:
\begin{itemize}[labelindent=0.5cm, leftmargin=*]
    \item \cref{supp:dataset} describes how we obtain the generative references for the data pairs used to train and evaluate, and shows some examples.
    \item \cref{supp:params} shows the full list and description for each operator and the order in which they are applied.
    \item \cref{supp:vqa} provides more detail on the VQA metrics used, showing their specific prompts.
    \item \cref{sec:ablations} reports all ablation experiments (loss function, $\ell_1$ weight, encoder, LoRA rank, training resolution, and proxy).
    \item \cref{sec:userstudy} describes the user study in detail: the instructions and interface shown to the participants, and presents in-depth results.
    \item \cref{sec:images} shows additional qualitative results across a wide range of photos and styles.
\end{itemize}

\section{Dataset}
\label{supp:dataset}

\paragraph{Edits.}
Every training pair consists of an original image and its FLUX.2-Klein~\cite{flux2} edit in one specific style. The prompt given to FLUX.2-Klein is an editing prompt containing a short style instruction:
\begin{quote}\small
\emph{Edit this photo by changing only its color and lighting: \{instruction\}. Keep the composition, objects, people, textures, and all fine details exactly the same. Do not add, remove, or move anything.}
\end{quote}
For example, \{instruction\} is ``give it the look of the film Amelie with warm greens and reds'' (Amélie) or ``give it a golden hour look with warm low sunlight'' (Golden Hour). We use 4 sampling steps and a fixed seed per photo and style. 

\paragraph{Styles.}
\Cref{tab:supp_styles} lists the 145 styles by group, including the 20 test styles, which are never seen in training. \Cref{fig:supp_styles} shows some examples. 

\begingroup
\def\ssDir{fig/supp/dataset}%
\def\ssPhoto{0002783}%
\def\ssTrain{input/Input, golden_hour/Golden Hour, teal_and_orange/Teal and Orange, moonlight/Moonlight,
             kodak_portra/Kodak Portra, cherry_blossom/Cherry Blossom Spring}%
\def\ssTest{sunrise/Sunrise, rainy_day/Rainy Day, amelie/Amélie,
            desert/Desert, old_masters/Old Masters, eighties_photo/1980s Photo}%
\colorlet{tzaccent}{slAccent}\definecolor{tzink}{HTML}{2E2E2E}\definecolor{tzmute}{HTML}{8A8A8A}%
\definecolor{tzline}{HTML}{C9C8C3}%
\begin{figure}[t]
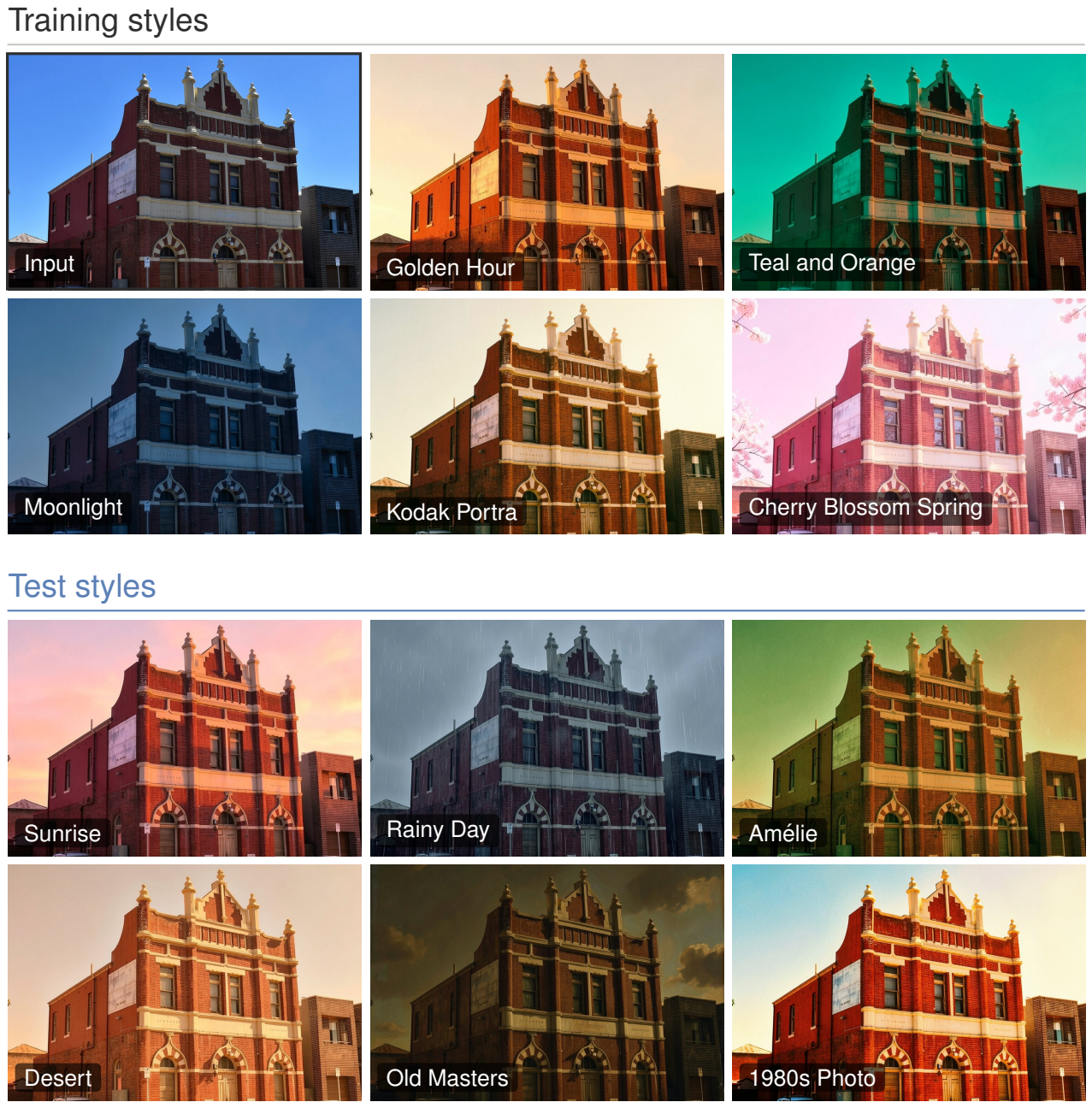

\centering
{\sffamily
\begin{tikzpicture}[x=1pt, y=1pt, every node/.style={inner sep=0pt, text=tzink},
    tag/.style={fill=black, fill opacity=0.6, text opacity=1, text=white, font=\tiny, inner xsep=2pt,
                inner ysep=1.3pt, rounded corners=1pt},
    hd/.style={font=\scriptsize, anchor=base west}]
  \pgfmathsetmacro{\TW}{\columnwidth}\pgfmathsetmacro{\G}{2}\pgfmathsetmacro{\HD}{13}\pgfmathsetmacro{\BG}{6}%
  \pgfmathsetmacro{\c}{(\TW-2*\G)/3}\pgfmathsetmacro{\rh}{\c*2/3}%
  \node[hd] at (0,-8) {Training styles};
  \draw[tzline, line width=0.4pt] (0,{-\HD+2}) -- (\TW,{-\HD+2});
  \foreach \f/\n [count=\k from 0] in \ssTrain{
    \pgfmathsetmacro{\xx}{mod(\k,3)*(\c+\G)}\pgfmathsetmacro{\yy}{-\HD-int(\k/3)*(\rh+\G)}%
    \node[anchor=north west] at (\xx,\yy) {\includegraphics[width=\c pt, height=\rh pt]{\ssDir/\ssPhoto/\f.jpg}};
    \node[tag, anchor=south west] at ({\xx+1.5},{\yy-\rh+1.5}) {\n};
  }
  \draw[tzink, line width=0.6pt] (0,-\HD) rectangle (\c,{-\HD-\rh});
  \pgfmathsetmacro{\Y}{-\HD-2*\rh-\G-\BG}%
  \node[hd, text=tzaccent] at (0,{\Y-8}) {Test styles}; %
  \draw[tzaccent, line width=0.4pt] (0,{\Y-\HD+2}) -- (\TW,{\Y-\HD+2});
  \foreach \f/\n [count=\k from 0] in \ssTest{
    \pgfmathsetmacro{\xx}{mod(\k,3)*(\c+\G)}\pgfmathsetmacro{\yy}{\Y-\HD-int(\k/3)*(\rh+\G)}%
    \node[anchor=north west] at (\xx,\yy) {\includegraphics[width=\c pt, height=\rh pt]{\ssDir/\ssPhoto/\f.jpg}};
    \node[tag, anchor=south west] at ({\xx+1.5},{\yy-\rh+1.5}) {\n};
  }
\end{tikzpicture}}
\caption{FLUX.2-Klein edits of one photo in training styles (top) and in test styles, never seen in training (bottom).}
\label{fig:supp_styles}
\end{figure}
\endgroup

\section{Retouching Parameters}
\label{supp:params}

This section goes into more detail on the renderer $R(x,\theta)$ parameters of the model. We provide the details of every operator in \cref{supp:ops} and explain the order in which they are applied in \cref{sec:supp_order}. Each operator follows a standard formulation, written so that it satisfies the four properties stated in the main paper:

\begin{enumerate}[labelindent=0.5cm, leftmargin=*]
  \item[(P1)] \emph{Identity.} $\theta_k=0$ leaves the image unchanged. Together with smoothness, this makes the strength
  slider $\theta(s)=s\,\hat\theta$ move continuously from the input photo to the full edit.
  \item[(P2)] \emph{Differentiability without clipping.} Every operator is $C^1$ in its input and its parameters, and no
  intermediate value is clipped, so gradients reach the first operator of the chain.
  \item[(P3)] \emph{No content synthesis.} Operators change tone, color, or the strength of existing detail. They never
  move pixels or add content.
  \item[(P4)] \emph{Resolution independence.} Spatial quantities are defined relative to the image size, so parameters
  predicted at $256\times256$ apply directly to the full-resolution photo.
\end{enumerate}

\subsection{Operators}
\label{supp:ops}

Our renderer $R$ is a fixed chain of interpretable operators.
The first group follows the twelve controls of Lightroom's Basic panel~\cite{lightroom}. Each control is implemented from the standard component it is named after. All constants (blur radii, mask softness, $C_0$, $k(\theta)$, and the ranges $m_k$) are fixed and not learned.

\paragraph{Temperature.}
The image is re-balanced as if lit by a
different color temperature, with Bradford chromatic adaptation~\cite{lam1985, fairchild2013} in linear light:
\begin{gather}
  x' = \ell^{-1}\big(M_{\mathrm{wb}}\,\ell(x)\big),\qquad 
  \label{eq:supp_wb1}\\
  M_{\mathrm{wb}} = M^{-1}B^{-1}\operatorname{diag}\!\Big(\frac{B\,w_{\mathrm{ref}}}{B\,w_{\mathrm{\theta}}}\Big)B\,M,
  \label{eq:supp_wb2}
\end{gather}
where $M$ maps linear sRGB to XYZ, $B$ is the Bradford matrix, $w_{\mathrm{ref}}$ is the reference white, and the source white $w_{\mathrm{\theta}}$ is moved along the Planckian locus by $\theta$ mired. $\theta>0$ makes the image warmer.

\paragraph{Tint.}
Tint moves the input's white in the direction perpendicular to the Planckian locus by $\theta$ $\Delta_{uv}$ and uses the same matrix $M_{\mathrm{wb}}$.

\begin{table}[t]
\centering
\caption{The 145 styles by group: 125 training styles and the 20 \emph{test} styles, never seen in training.}
\label{tab:supp_styles}
\scriptsize
\setlength{\tabcolsep}{3pt}
\newcommand{\teststyles}[1]{\par\vspace{1.5pt}\textit{Test:} #1}%
\begin{tabular}{@{}p{1.45cm}p{\dimexpr\columnwidth-1.45cm-6pt\relax}@{}}
\toprule
Group & Styles\tabularnewline
\midrule
\raggedright Light \& time & \raggedright Backlit Glow, Blue Hour, Candlelight, Fluorescent Light, Golden Hour, High Noon, Midnight, Moonlight, Morning Haze, Neon Night, Sodium Streetlight, Sunset, Tungsten Indoor, Twilight
\teststyles{Dusk, Sunrise}\tabularnewline
\midrule
\raggedright Weather \& place & \raggedright Alpine Morning, Arctic, Autumn, California Beach, Cherry Blossom Spring, Cold Winter Day, Crisp Morning, Foggy, Frosty, Harvest Season, Hazy Summer, Mediterranean Summer, Moon Surface, Rainforest, Savanna, Scandinavian, Stormy, Summer Heat, Swamp, Tokyo Night, Tropical Paradise, Underwater, Warm Spring Day, Winter Night
\teststyles{Desert, Havana, Mars, Monsoon, Rainy Day}\tabularnewline
\midrule
\raggedright Mood & \raggedright Cheerful, Cozy, Dark and Moody, Dreamy, Eerie, Energetic, Ethereal, Gloomy, Hopeful, Luxurious, Melancholic, Nostalgic, Playful, Romantic, Serene, Tense, Tranquil
\teststyles{Lonely, Mysterious, Whimsical}\tabularnewline
\midrule
\raggedright Film & \raggedright 1960s Photo, Blade Runner 2049, Breaking Bad Mexico, CineStill 800T, Cross Processed, Disposable Camera, Ektachrome, Expired Film, Faded Vintage Film, Fuji Velvia, Gotham Night, Instant Photo, Kodachrome, Kodak Portra, Lomography, Mad Max, Sepia, The Matrix, The Revenant, VHS Colors, Wes Anderson
\teststyles{1980s Photo, Amélie, Fuji Superia, Seventies Photo}\tabularnewline
\midrule
\raggedright Cinematic & \raggedright Bleach Bypass, Bronze, Cold Spy Thriller, Cotton Candy, Crimson, Cyberpunk, Emerald, Fantasy, Green Thriller, High Key, Horror, Jewel Tones, Low Key, Magenta Teal Duotone, Mint and Peach, Muted Earth Tones, Nordic Noir, Pastel, Post-Apocalyptic, Sci-Fi, Summer Blockbuster, Synthwave, Teal and Orange, Vibrant Pop, Western
\teststyles{Purple Haze, Rose Gold, War Movie}\tabularnewline
\midrule
\raggedright Art \& mono & \raggedright Autochrome, Black and White, Blue Monotone, Edward Hopper, Hand Tinted Photo, High Contrast B\&W, Infrared, Night Vision, Security Camera, Technicolor, Vaporwave
\teststyles{Cyanotype, Old Masters}\tabularnewline
\midrule
\raggedright Attributes & \raggedright Bright and Cool, Cool and Crisp, Desaturated Cool, Green Tint, Magenta Tint, Punchy, Warm and Faded, Warm and Saturated
\teststyles{Dark and Warm}\tabularnewline
\midrule
\raggedright Basic & \raggedright Contrast, Exposure, Saturation, Shadows, Temperature\tabularnewline
\bottomrule
\end{tabular}
\end{table}

\paragraph{Exposure.}
Exposure is a gain computed in linear light:
\begin{equation}
  x'=\ell^{-1}\big(\ell(x)\,2^{\theta}\big),
  \label{eq:supp_exposure}
\end{equation}
where $x$ is the input image, $\ell(x)$ is a $C^1$ variant of the sRGB transfer function~\cite{iec61966_2_1}, and $\theta$ is measured in photographic stops (EV).

\paragraph{Channel mixer.}
The channel mixer is defined as
$$x'=\ell^{-1}\big(M_{\mathrm{mix}}\,\ell(x)\big)$$ 
with
\begin{equation}
  (M_{\mathrm{mix}})_{ij}=\theta_{ij}\ (i\neq j),\qquad (M_{\mathrm{mix}})_{ii}=1-\textstyle\sum_{j\neq i}\theta_{ij},
  \label{eq:supp_mixer}
\end{equation}
where $\theta_{ij}$ mixes input channel $j$ into output channel $i$. Rows sum to one, so neutral pixels are unchanged.

\paragraph{Offsets.}
A per-channel offset on the encoded values, $x'_c=x_c+\theta_c$, as in the ASC Color Decision List~\cite{pines2009asc}. Offsets lift or lower each
channel uniformly, which produces the colored blacks typical of film looks. 

\paragraph{RGB tone curves.}
Our curves are monotone by construction, following~\cite{namedcurves}. Each curve has five knots at $t_k=k/6$
and fixed endpoints $(0,0)$ and $(1,1)$. Knots are joined by monotone cubic Hermite interpolation, and the curve is extended linearly outside $[0,1]$.
The RGB curves apply one curve per encoded channel (15 parameters).

\paragraph{Tone.}
Similar to the RGB tone curves, Tone modifies the Luma channel with a curve. The curve is controlled by five knots at $t_k=k/6$
with fixed endpoints $(0,0)$ and $(1,1)$.

\paragraph{Saturation and vibrance.}
Both scale the chroma $(a^*,b^*)$ in CIELAB and keep $L^*$ fixed, so they do not undo the tonal edit.

Saturation uses the gain $1+\theta$.

Vibrance uses $1+\theta\,e^{-(C^*/C_0)^2}$ with $C^*=\sqrt{a^{*2}+b^{*2}}$ and $C_0=40$. 

Similar to Lightroom's vibrance~\cite{adobe_tonecolor}, it mostly affects pastel colors and protects already saturated ones.

\paragraph{Clarity and texture.}
Both are unsharp masks. As in Lightroom~\cite{adobe_masking, wendt2019texture}, clarity changes coarse local contrast (luma detail added to all channels), and texture changes fine detail (per channel):
\begin{gather}
  x' = x + k(\theta)\,\big(Y' - G_{\sigma_c}*Y'\big),\qquad
  \label{eq:supp_clarity}\\
  x' = x + \theta\,\big(x - G_{\sigma_t}*x\big),
  \label{eq:supp_texture}
\end{gather}
where $G_\sigma$ is a Gaussian blur with standard deviation $\sigma$, and $k(\theta)=0.65\,\theta+0.35\,\theta^2$, $\sigma_c=0.04\cdot \min(H,W)$, and $\sigma_t=0.004\cdot\min(H,W)$.

\paragraph{Graduated filter and vignette.}
Both are exposure changes in linear light that depend on position, like a graduated ND filter or lens falloff. 

\noindent The graduated filter applies an $e$ EV value through a soft linear ramp:
\begin{gather}
  m(u,v)=\operatorname{sigmoid}\!\Big(-\frac{v\cos\varphi+u\sin\varphi-p}{0.3}\Big),\\
  x'=\ell^{-1}\!\big(\ell(x)\,2^{\,e\cdot m(u,v)}\big),
  \label{eq:supp_grad}
\end{gather}
where $\varphi$ sets its direction ($0$: top, $90^\circ$: left) and $p$ its midline. 

\noindent The vignette is
\begin{equation}
  x'=\ell^{-1}\!\big(\ell(x)\,2^{-\theta\,\rho^2}\big),\qquad \rho^2=\tfrac12\,(u^2+v^2),
  \label{eq:supp_vig}
\end{equation}
so the center is unchanged and the corners change by $-\theta$ EV.

\subsection{Order of operations}\label{sec:supp_order}
\label{supp:order}
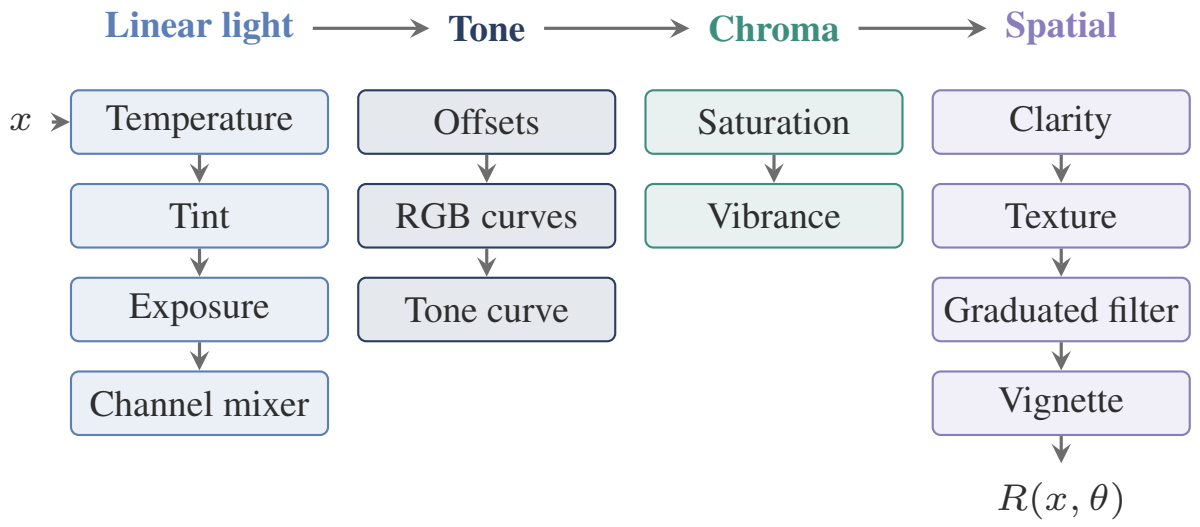
\begin{figure}[t]
\centering
\begin{tikzpicture}[
  font=\scriptsize, x=1cm, y=1cm,
  supop/.style={draw=#1, fill=#1!12, rounded corners=1.5pt, minimum width=17mm, minimum height=4.2mm,
                inner sep=1pt, align=center, text=slInk},
  suphead/.style={font=\scriptsize\bfseries, text=#1, align=center, minimum height=4mm},
  supar/.style={->, >=stealth, semithick, slInk!70}]
  \foreach \c/\col/\name/\ops [count=\i] in {
      0/slAccent/{Linear light}/{Temperature,Tint,Exposure,Channel mixer},
      1.9/slSecond/{Tone}/{Offsets,RGB curves,Tone curve},
      3.8/slThird/{Chroma}/{Saturation,Vibrance},
      5.7/slFourth/{Spatial}/{Clarity,Texture,Graduated filter,Vignette}} {
    \node[suphead=\col] (sh\i) at (\c,0) {\name};
    \foreach \o [count=\j] in \ops {
      \node[supop=\col] (sn\i-\j) at (\c,-0.62*\j) {\o};
    }
  }
  \foreach \a/\b in {sn1-1/sn1-2, sn1-2/sn1-3, sn1-3/sn1-4, sn2-1/sn2-2, sn2-2/sn2-3, sn3-1/sn3-2,
                     sn4-1/sn4-2, sn4-2/sn4-3, sn4-3/sn4-4, sh1/sh2, sh2/sh3, sh3/sh4}
    \draw[supar] (\a) -- (\b);
  \node[text=slInk, anchor=east] (sx) at ([xshift=-1.2mm]sn1-1.west) {$x$};
  \draw[supar] (sx) -- (sn1-1);
  \node[text=slInk, anchor=north] (sy) at ([yshift=-1.8mm]sn4-4.south) {$R(x,\theta)$};
  \draw[supar] (sn4-4) -- (sy);
\end{tikzpicture}
\caption{Order of operations in $R$: top to bottom within each stage, stages left to right.}
\label{fig:supp_order}
\end{figure}

$R$ applies the operators in the fixed order of \cref{fig:supp_order}, following camera pipelines, where temperature, tint, exposure, and
channel mixer act on linear data before tone rendering~\cite{ramanath2005, karaimer2016}. Then, modifications in tone are applied (offsets, RGB curves, tone curve). After that, modifications to the chroma are added
(saturation, vibrance). The renderer ends with the spatial effects (clarity, texture, graduated filter, vignette).

\section{VQA Metrics}
\label{supp:vqa}
We use a VLM as a judge, as proposed in~\cite{kumari2025npedit}. In our case, both VQA scores use Qwen3-VL-8B-Instruct~\cite{qwen3-vl} as a judge. The VQA sees the input photo and the edited result and answers a yes/no question. The score is read from the first answer token in a single forward
pass, without sampling: $s = P(\text{Yes}) / \big(P(\text{Yes}) + P(\text{No})\big)$. The prompts are, verbatim ({\small\texttt{\{instruction\}}} is the case's text instruction, see \cref{supp:dataset}):

\begin{quote}\small
\textbf{VQA-edit}: \emph{The first image is the original. The second is an edited version of it.
Has this edit been applied to the second image: ``\{instruction\}''? Answer with only Yes or No.}

\textbf{VQA-id}: \emph{The first image is the original photo. The second image should be the same photo with only
its colors and lighting changed. Look carefully at every part of the second image, including the sky, the background
and the edges. Does the second image contain any object, plant, texture, light source, weather effect, or other detail
that is not in the first image, or is anything from the first image missing? Answer with only Yes or No.}
\end{quote}

\section{Ablation Study}
\label{sec:ablations}

Each ablation changes only one component of SlideIt and retrains the parameter predictor. All other settings stay as in the paper model (SigLIP~2 B/16-256 with LoRA rank 16, Bhattacharyya histogram loss, $\lambda{=}0.2$, $256$\,px inputs). All models are evaluated in reference mode on the LSDIR test set (same as Table 1 in the main paper). The row marked \emph{ours} is the paper model.

\paragraph{Loss function.}
We compare the Bhattacharyya distance between soft CIELAB histograms, the one used by our method, with the earth mover's distance (EMD) between the cumulative histograms. Both losses give almost the same results (\cref{tab:supp_loss}). EMD reaches a lower MS-SWD, which is expected: MS-SWD is itself a sliced Wasserstein distance, so an EMD loss optimizes it almost directly. Bhattacharyya remains better on all other measures.

\begin{table}[t!]
\centering
\caption{Loss function. \emph{Content}: fidelity to the input's content. \emph{Reference}: fidelity to the reference look.}
\label{tab:supp_loss}
\footnotesize
\setlength{\tabcolsep}{4pt}%
\setlength{\aboverulesep}{0.3ex}\setlength{\belowrulesep}{0.3ex}%
\begin{tabular}{@{}llcc@{}}
\toprule
& Measure & Bhattacharyya (ours) & EMD \\
\midrule
Content & SSIM$\uparrow$ & \textbf{.984} & .983\\
 & VQA-id$\downarrow$ & \textbf{.010} & .011 \\
\midrule
Reference & MS-SWD$\downarrow$ & 3.09 & \textbf{2.73} \\
 & VQA-edit$\uparrow$ & \textbf{.788} & .781 \\
\midrule
\end{tabular}
\end{table}

\begin{figure}[t]
\centering
\includegraphics[width=\linewidth]{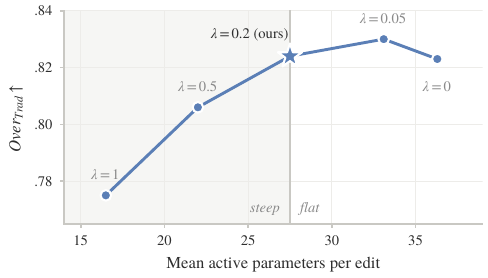}
\caption{$\mathrm{Over}_{\mathrm{Trad}}$ \vs mean number of active parameters per edit, one point per $\lambda$. Sparser models (shaded) lose fidelity quickly, while denser ones give almost no further advantage. The knee is at $\lambda{=}0.2$.}
\label{fig:supp_lambda_trad}
\end{figure}

\paragraph{$\ell_1$ weight.}
$\lambda$ trades sparsity for fidelity (\cref{tab:supp_l1}). From $\lambda{=}0$ to $\lambda{=}1$, the mean number of active parameters drops from 36.3 to 16.5 and MS-SWD rises from 2.96 to 4.06. We select $\lambda{=}0.2$ because this value gives the knee point of the curve comparing the Overall result (with traditional metrics, $\mathrm{Over}_{\mathrm{Trad}}$) and the number of parameters (\cref{fig:supp_lambda_trad}). With a larger $\lambda$ (sparser models), fidelity drops quickly. In contrast, with a smaller $\lambda$ (denser models), the models suffer in terms of content preservation. Moreover, each additional active parameter adds only .001 units of $\mathrm{Over}_{\mathrm{Trad}}$, three times less than before the knee. Also, selecting the knee point is important, as fewer active parameters make each edit easier to read and adjust.

\begin{table}[t!]
\centering
\caption{$\ell_1$ weight $\lambda$. In parentheses: mean number of active parameters per edit ($|\theta_k|>0.05\,m_k$).}
\label{tab:supp_l1}
\footnotesize
\setlength{\tabcolsep}{1.6pt}%
\setlength{\aboverulesep}{0.3ex}\setlength{\belowrulesep}{0.3ex}%
\begin{tabular}{@{}lcccccc@{}}
\toprule
& \multicolumn{2}{c}{Overall} & \multicolumn{2}{c}{Content} & \multicolumn{2}{c}{Fidelity} \\
\cmidrule(lr){2-3} \cmidrule(lr){4-5} \cmidrule(l){6-7}
$\lambda$ (active) & Trad. $\uparrow$ & VQA$\uparrow$ & SSIM$\uparrow$ & VQA-id$\downarrow$ & MS-SWD$\downarrow$ & VQA-edit$\uparrow$ \\
\midrule
0 (36.3) & .823 & \textbf{.794} & .975 & .009 & 2.96 & \textbf{.801} \\
0.05 (33.1) & \textbf{.830} & .782 & .979 & .011 & \textbf{2.88} & .790 \\
0.2 (27.5) ours & .824 & .780 & .984 & .010 & 3.09 & .788 \\
0.5 (22.0) & .806 & .761 & .985 & .007 & 3.46 & .766 \\
1 (16.5) & .775 & .717 & \textbf{.986} & \textbf{.005} & 4.06 & .720 \\
\bottomrule
\end{tabular}
\end{table}

\begingroup
\def\rsDir{fig/supp}%
\def\rsCase{0000597__war_movie}%
\colorlet{tzaccent}{slAccent}\definecolor{tzink}{HTML}{2E2E2E}\definecolor{tzmute}{HTML}{8A8A8A}%
\definecolor{tzline}{HTML}{C9C8C3}\definecolor{pnbg}{HTML}{F6F6F4}\definecolor{pntrack}{HTML}{C9C9C6}%
\def\rsSa{0.484}%
\def\rsSb{0.033}%
\def\rsSc{-0.641}%
\def\rsSd{0.666}%
\def\rsSe{0.116}%
\def\rsSf{-0.265}%
\def\rsSg{-0.085}%
\def\rsSh{0.112}%
\def\rsSi{0.052}%
\def\rsSj{0.025}%
\def\rsSk{0.085}%
\def\rsSl{-0.188}%
\def\rsCR{(0.000,0.000)(0.050,0.056)(0.100,0.112)(0.150,0.161)(0.200,0.194)(0.250,0.218)(0.300,0.242)(0.350,0.280)(0.400,0.347)(0.450,0.430)(0.500,0.504)(0.550,0.568)(0.600,0.629)(0.650,0.681)(0.700,0.719)(0.750,0.747)(0.800,0.775)(0.850,0.814)(0.900,0.870)(0.950,0.936)(1.000,1.000)}
\def\rsCG{(0.000,0.000)(0.050,0.051)(0.100,0.102)(0.150,0.151)(0.200,0.195)(0.250,0.235)(0.300,0.275)(0.350,0.318)(0.400,0.363)(0.450,0.412)(0.500,0.466)(0.550,0.535)(0.600,0.613)(0.650,0.681)(0.700,0.723)(0.750,0.752)(0.800,0.780)(0.850,0.819)(0.900,0.874)(0.950,0.938)(1.000,1.000)}
\def\rsCB{(0.000,0.000)(0.050,0.045)(0.100,0.091)(0.150,0.130)(0.200,0.159)(0.250,0.179)(0.300,0.200)(0.350,0.232)(0.400,0.282)(0.450,0.345)(0.500,0.414)(0.550,0.499)(0.600,0.596)(0.650,0.679)(0.700,0.730)(0.750,0.766)(0.800,0.800)(0.850,0.841)(0.900,0.892)(0.950,0.946)(1.000,1.000)}
\def\rsZx{0.3492}\def\rsZy{0.2619}\def\rsZw{0.2500}
\def\rsDa{0.61}\def\rsDb{0.37}\def\rsWfull{1464}
\def\rsStyle{War Movie}
\begin{figure*}[t!]
\centering
{\sffamily
\begin{tikzpicture}[x=1pt, y=1pt, every node/.style={inner sep=0pt, text=tzink},
    tag/.style={fill=black, fill opacity=0.6, text opacity=1, text=white, font=\tiny, inner xsep=2pt,
                inner ysep=1.3pt, rounded corners=1pt},
    hd/.style={font=\scriptsize, anchor=base}, pn/.style={font=\fontsize{4.8}{5}\selectfont, text=tzink},
    arr/.style={-stealth, line width=0.5pt, draw=tzmute}]
  \pgfmathsetmacro{\TW}{\textwidth}\pgfmathsetmacro{\G}{2.5}\pgfmathsetmacro{\HD}{11}\pgfmathsetmacro{\AR}{14}%
  \pgfmathsetmacro{\c}{0.158*\TW}\pgfmathsetmacro{\rh}{\c*2/3}%
  \pgfmathsetmacro{\PW}{\TW-4*\c-2*\G-2*\AR}%
  \pgfmathsetmacro{\Hall}{\HD+2*\rh+\HD}%
  \node[hd] at ({\c/2},-8) {Input};
  \node[anchor=north west] at (0,-\HD) {\includegraphics[width=\c pt, height=\rh pt]{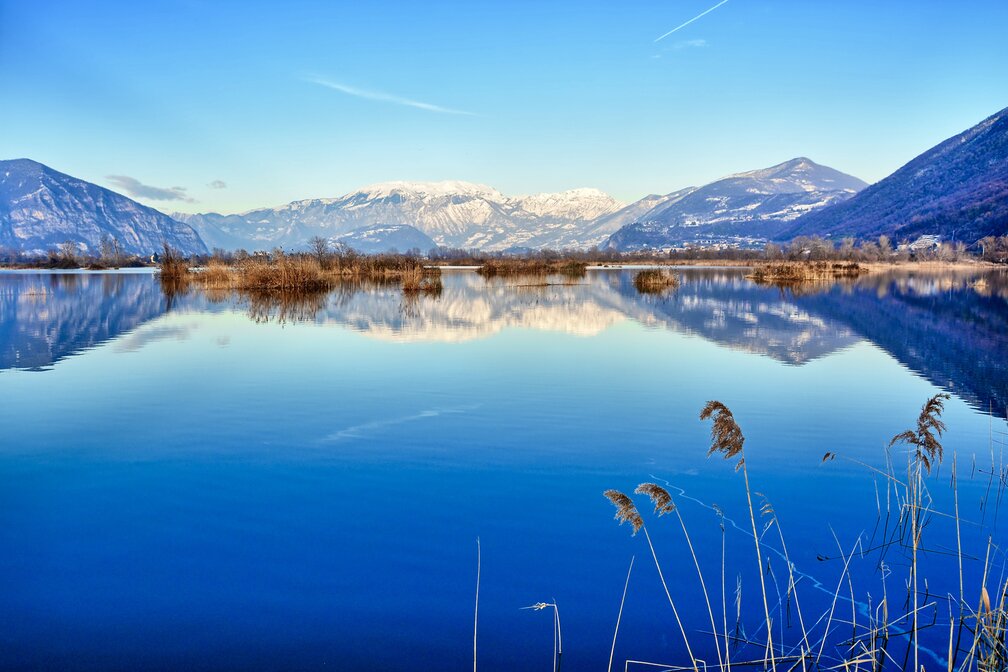}};
  \node[hd] at ({\c/2},{-\HD-\rh-8}) {Reference};
  \node[anchor=north west] at (0,{-2*\HD-\rh}) {\includegraphics[width=\c pt, height=\rh pt]{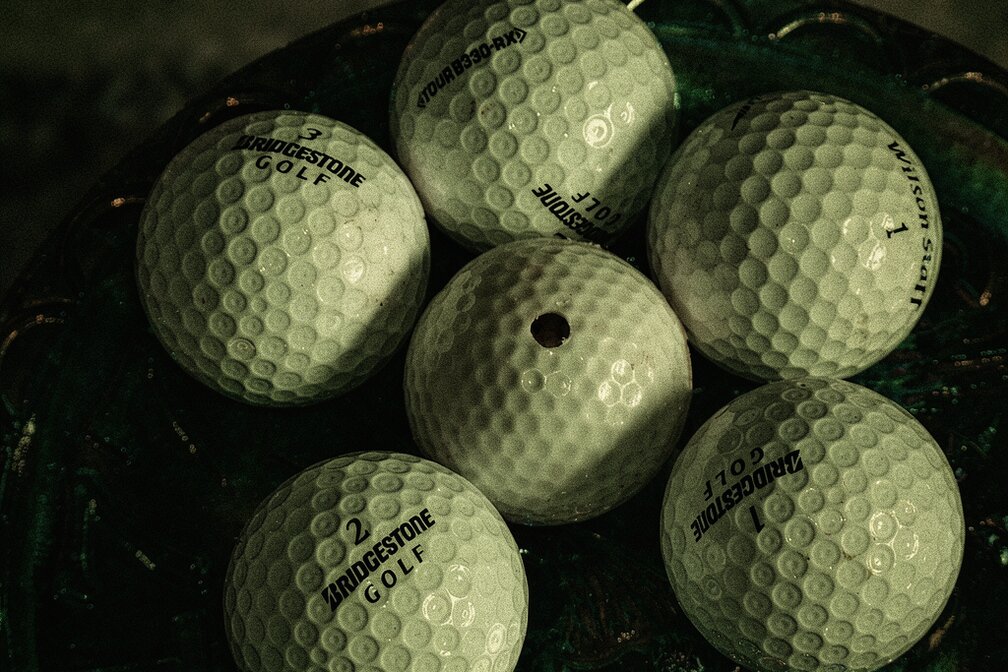}};
  \pgfmathsetmacro{\X}{\c+\AR}\pgfmathsetmacro{\Yb}{-\HD}\pgfmathsetmacro{\Ybot}{-\Hall}\pgfmathsetmacro{\PH}{\Yb-\Ybot}%
  \draw[arr] ({\c+2},{-\HD-\rh-\HD/2}) -- ({\X-2},{-\HD-\rh-\HD/2});
  \node[hd, anchor=base west] at (\X,-8) {Predicted controls \textcolor{tzmute}{\tiny once, from 256\,px}};
  \draw[tzline, line width=0.4pt, fill=pnbg, rounded corners=2pt] (\X,\Yb) rectangle ({\X+\PW},\Ybot);
  \pgfmathsetmacro{\FT}{15}\pgfmathsetmacro{\GT}{0}%
  \pgfmathsetmacro{\RHt}{(\PH-\FT-2*\GT-4)/6}%
  \pgfmathsetmacro{\cw}{(\PW-12)/2}\pgfmathsetmacro{\LBW}{27}\pgfmathsetmacro{\VW}{10}%
  \pgfmathsetmacro{\SL}{\cw-\LBW-\VW-4}%
  \foreach \k/\n/\col/\rr [count=\r from 0] in {a/Temp/0/0, b/Tint/0/1, i/Texture/0/2, j/Clarity/0/3,
      k/Vibrance/0/4, l/Saturation/0/5, c/Exposure/1/0, d/Contrast/1/1, e/Highlights/1/2, f/Shadows/1/3,
      g/Whites/1/4, h/Blacks/1/5}{
    \pgfmathsetmacro{\gx}{\X+3+\col*(\cw+6)}\pgfmathsetmacro{\xs}{\gx+\LBW}%
    \pgfmathsetmacro{\yy}{\Yb-2-\GT-(\col==0 ? (\rr+0.5)*\RHt+(\rr>1)*\GT : (\rr+0.5)*(\RHt+\GT/6))}%
    \pgfmathsetmacro{\u}{\csname rsS\k\endcsname}%
    \ifnum\r=0
      \shade[left color=blue!45!cyan, right color=yellow!80!orange] (\xs,{\yy-0.5}) rectangle ({\xs+\SL},{\yy+0.5});
    \else\ifnum\r=1
      \shade[left color=green!55!black, right color=magenta!70] (\xs,{\yy-0.5}) rectangle ({\xs+\SL},{\yy+0.5});
    \else
      \fill[pntrack] (\xs,{\yy-0.45}) rectangle ({\xs+\SL},{\yy+0.45});
    \fi\fi
    \draw[tzmute, line width=0.3pt] ({\xs+\SL/2},{\yy-1.3}) -- ({\xs+\SL/2},{\yy+1.3});
    \pgfmathtruncatemacro{\vv}{round(100*\u)}%
    \node[pn, anchor=west] at (\gx,\yy) {\n};
    \fill[tzaccent] ({\xs+\SL*(\u+1)/2},\yy) circle (1.45pt);
    \node[pn, anchor=east, text=tzmute] at ({\gx+\cw-2},\yy) {\ifnum\vv>0 +\fi\ifnum\vv<0 -\the\numexpr-\vv\relax\else\vv\fi};
  }
  \pgfmathsetmacro{\Yc}{\Ybot+\FT}%
  \draw[tzline, line width=0.4pt] ({\X+3},\Yc) -- ({\X+\PW-3},\Yc);
  \node[pn, anchor=west, text=tzmute] at ({\X+3},{\Yc-\FT/2}) {+\,28};
  \pgfmathsetmacro{\chw}{(\PW-17)/4}%
  \foreach \t/\m [count=\q from 0] in {Curves/15, Mixer/6, Offsets/3, Effects/4}{
    \pgfmathsetmacro{\cx}{\X+14+\q*\chw}\pgfmathsetmacro{\cy}{\Yc-\FT/2}%
    \draw[tzline, line width=0.35pt, fill=white, rounded corners=1.5pt] (\cx,{\cy-4.2}) rectangle ({\cx+\chw-2},{\cy+4.2});
    \begin{scope}[shift={({\cx+1.6},{\cy-2.9})}, x=5.8pt, y=5.8pt]
      \ifcase\q
        \draw[pntrack, line width=0.3pt] (0,0) rectangle (1,1);
        \draw[red!75, line width=0.35pt] plot coordinates {\rsCR};
        \draw[green!60!black, line width=0.35pt] plot coordinates {\rsCG};
        \draw[blue!70!cyan, line width=0.35pt] plot coordinates {\rsCB};
      \or
        \foreach \cc [count=\mm from 0] in {red!75, orange, yellow!85!orange, green!60!black, cyan!70!blue, magenta!70}{
          \fill[\cc] ({0.17+mod(\mm,3)*0.33},{0.75-int(\mm/3)*0.5}) circle (0.14);}
      \or
        \fill[red!70] (0.05,0.1) rectangle (0.3,0.65); \fill[green!55!black] (0.375,0.1) rectangle (0.625,0.9);
        \fill[blue!65!cyan] (0.7,0.1) rectangle (0.95,0.45);
      \or
        \shade[inner color=white, outer color=tzink!75] (0,0.05) rectangle (1,0.95);
      \fi
    \end{scope}
    \node[pn, anchor=west, font=\fontsize{4.4}{4.6}\selectfont] at ({\cx+8.6},\cy) {\t\ \textcolor{tzmute}{\m}};
  }
  \pgfmathsetmacro{\XR}{\X+\PW+\AR}%
  \draw[arr] ({\X+\PW+2},{-\HD-\rh-\HD/2}) -- ({\XR-2},{-\HD-\rh-\HD/2});
  \foreach \f/\lab/\de [count=\k from 0] in {256/{256\,px}/\rsDa, 1024/{1024\,px}/\rsDb, full/{\rsWfull\,px (full)}/}{
    \pgfmathsetmacro{\xx}{\XR+\k*(\c+\G)}%
    \node[hd] at ({\xx+\c/2},-8) {\lab};
    \node[hd, text=tzmute, font=\tiny] at ({\xx+\c/2},{-\HD-\rh-8}) {zoom};
    \node[anchor=north west] at (\xx,-\HD) {\includegraphics[width=\c pt, height=\rh pt]{\rsDir/\rsCase/r\f.jpg}};
    \draw[white, line width=0.6pt] ({\xx+\rsZx*\c},{-\HD-\rsZy*\rh}) rectangle ({\xx+(\rsZx+\rsZw)*\c},{-\HD-\rsZy*\rh-\rsZw*\c*2/3});
    \node[anchor=north west] at (\xx,{-2*\HD-\rh}) {\includegraphics[width=\c pt, height=\rh pt]{\rsDir/\rsCase/z\f.jpg}};
    \draw[tzline, line width=0.4pt] (\xx,{-2*\HD-\rh}) rectangle ({\xx+\c},{-2*\HD-2*\rh});
  }
  \pgfmathsetmacro{\xx}{\XR+2*(\c+\G)}%
  \draw[tzaccent, line width=0.9pt] (\xx,-\HD) rectangle ({\xx+\c},{-\HD-\rh});
  \draw[tzaccent, line width=0.9pt] (\xx,{-2*\HD-\rh}) rectangle ({\xx+\c},{-2*\HD-2*\rh});
\end{tikzpicture}}
\caption{Resolution independence. The controls are predicted once from 256\,px inputs and applied to the photo at 256\,px, 1024\,px, and its full resolution (bottom: zoom of the marked region). The look is the same at every size, the full-resolution render keeps
all the detail of the photo.}
\label{fig:supp_res}
\end{figure*}
\endgroup

\paragraph{Encoder.}
DINOv3 and MAE reach almost the same results as SigLIP~2 (\cref{tab:supp_enc}), so SlideIt does not depend on a specific encoder. We use SigLIP~2 because it has the highest overall scores and VQA-edit and the lowest MS-SWD, ties on SSIM, and no other encoder is significantly better on any measure. MAE is significantly worse on $\mathrm{Over}_{\mathrm{Trad}}$, $\mathrm{Over}_{\mathrm{VQA}}$, SSIM, and MS-SWD.

\begin{table}[t!]
\centering
\caption{Image encoder, all with LoRA rank 16 (MAE: WebSSL 300M).}
\label{tab:supp_enc}
\footnotesize
\setlength{\tabcolsep}{1.6pt}%
\setlength{\aboverulesep}{0.3ex}\setlength{\belowrulesep}{0.3ex}%
\begin{tabular}{@{}lcccccc@{}}
\toprule
& \multicolumn{2}{c}{Overall} & \multicolumn{2}{c}{Content} & \multicolumn{2}{c}{Fidelity} \\
\cmidrule(lr){2-3} \cmidrule(lr){4-5} \cmidrule(l){6-7}
Encoder & Trad. $\uparrow$ & VQA$\uparrow$ & SSIM$\uparrow$ & VQA-id$\downarrow$ & MS-SWD$\downarrow$ & VQA-edit$\uparrow$ \\
\midrule
SigLIP~2 (ours) & \textbf{.824} & \textbf{.780} & \textbf{.984} & .010 & \textbf{3.09} & \textbf{.788} \\
DINOv3-B & .823 & .775 & \textbf{.984} & \textbf{.009} & 3.10 & .783 \\
MAE & .816 & .770 & .983 & .012 & 3.22 & .779 \\
\bottomrule
\end{tabular}
\end{table}

\paragraph{Encoder adaptation.}
Adapting the encoder is essential (\cref{tab:supp_lora}): with a frozen encoder, $\mathrm{Over}_{\mathrm{Trad}}$\ drops from .824 to .579, VQA-edit drops by .11, and MS-SWD more than doubles. LoRA ranks 4 to 32 perform alike ($\mathrm{Over}_{\mathrm{Trad}}$ within .001, none significantly different), so a small adapter suffices and full fine-tuning of the ${\sim}86$\,M encoder parameters ($55\times$ rank 16) is not needed. We use rank 16: rank 4 preserves content a bit worse (SSIM), and doubling the rank to 32 brings no significant gain in fidelity. Training takes about 2.2\,h on one L40S with LoRA, against 1.85\,h with a frozen encoder.

\begin{table}[t!]
\centering
\caption{Frozen encoder \vs LoRA ranks. In parentheses, trainable parameters in millions (prediction head included).}
\label{tab:supp_lora}
\footnotesize
\setlength{\tabcolsep}{1.6pt}%
\setlength{\aboverulesep}{0.3ex}\setlength{\belowrulesep}{0.3ex}%
\begin{tabular}{@{}lcccccc@{}}
\toprule
& \multicolumn{2}{c}{Overall} & \multicolumn{2}{c}{Content} & \multicolumn{2}{c}{Fidelity} \\
\cmidrule(lr){2-3} \cmidrule(lr){4-5} \cmidrule(l){6-7}
LoRA rank & Trad. $\uparrow$ & VQA$\uparrow$ & SSIM$\uparrow$ & VQA-id$\downarrow$ & MS-SWD$\downarrow$ & VQA-edit$\uparrow$ \\
\midrule
frozen (0.40) & .579 & .664 & .978 & .014 & 7.75& .674 \\
4 (0.70) & \textbf{.824} & .776 & .982 & .011 & \textbf{3.07} & .785 \\
16 (1.58) ours & \textbf{.824} & .780 & \textbf{.984} & .010 & 3.09 & .788 \\
32 (2.76) & .823 & \textbf{.782} & \textbf{.984} & \textbf{.009} & 3.11 & \textbf{.789} \\
\bottomrule
\end{tabular}
\end{table}

\begin{figure*}[t]
  \centering
  \def\tchDir{fig/supp/proxy}%
  \colorlet{tchaccent}{slAccent}\colorlet{tchink}{slInk}\colorlet{tchmute}{slMute}\colorlet{tchline}{slLine}%
  \sffamily
  \begin{tikzpicture}[x=1pt, y=1pt, every node/.style={inner sep=0pt, text=tchink},
      hdr/.style={font=\footnotesize, anchor=base}, sub/.style={font=\scriptsize, text=tchmute, anchor=base}]
    \pgfmathsetmacro{\TW}{\textwidth}\pgfmathsetmacro{\g}{3}\pgfmathsetmacro{\G}{10}%
    \pgfmathsetmacro{\C}{(\TW-2*\G-2*\g)/5}\pgfmathsetmacro{\CH}{\C*2/3}%
    \pgfmathsetmacro{\Xa}{\C+\G}\pgfmathsetmacro{\Xb}{\Xa+\C+\g}%
    \pgfmathsetmacro{\Xc}{\Xb+\C+\G}\pgfmathsetmacro{\Xd}{\Xc+\C+\g}%
    \pgfmathsetmacro{\Yt}{-24}%
    \node[hdr] at ({\C/2},{\Yt+4}) {Input};
    \node[hdr] at ({(\Xa+\Xb+\C)/2},{\Yt+15}) {FLUX.2-Klein};
    \node[hdr] at ({(\Xc+\Xd+\C)/2},{\Yt+15}) {Qwen-Image-Edit\ \textcolor{tchmute}{\scriptsize}};
    \draw[tchline, line width=0.4pt] (\Xa,{\Yt+11.5}) -- ({\Xb+\C},{\Yt+11.5});
    \draw[tchline, line width=0.4pt] (\Xc,{\Yt+11.5}) -- ({\Xd+\C},{\Yt+11.5});
    \foreach \x/\t in {\Xa/Reference, \Xc/Reference}{\node[sub] at ({\x+\C/2},{\Yt+4}) {\t};}
    \foreach \x in {\Xb, \Xd}{\node[hdr, text=tchaccent] at ({\x+\C/2},{\Yt+4}) {SlideIt};}
    \foreach \r in {1,2}{
      \pgfmathsetmacro{\Y}{\Yt-(\r-1)*(\CH+\g)}%
      \foreach \x/\f in {0/input, \Xa/ref_flux, \Xb/ours_flux, \Xc/ref_qwen, \Xd/ours_qwen}{
        \node[anchor=north west] at (\x,\Y) {\includegraphics[width=\C pt, height=\CH pt]{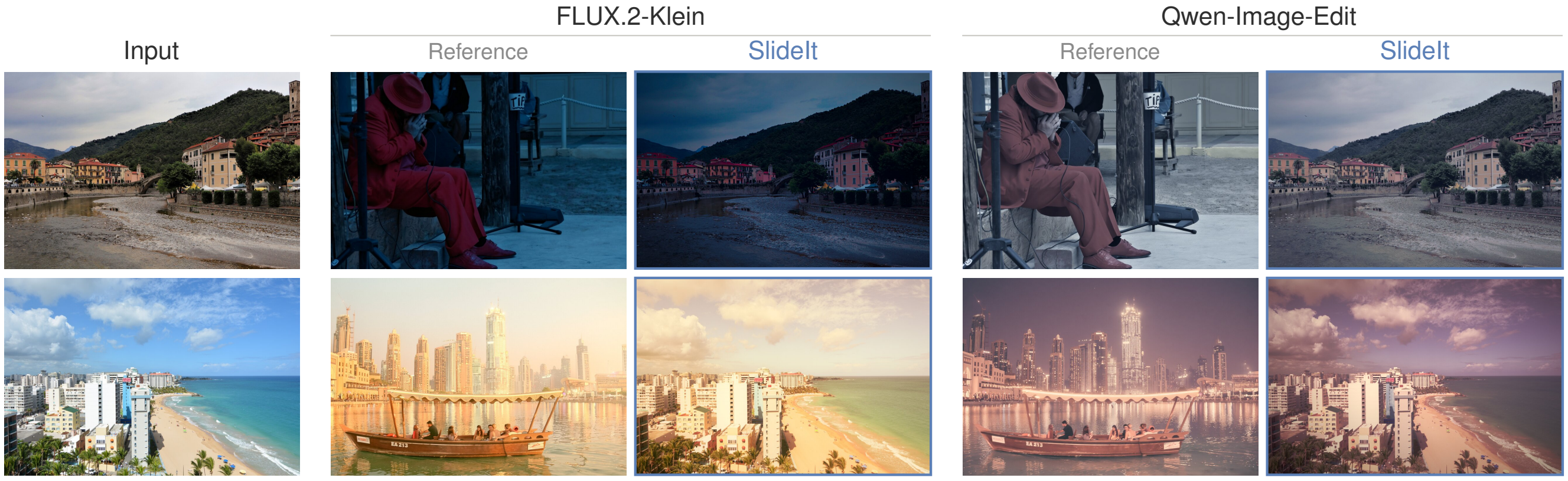}};
      }
      \foreach \x in {\Xb, \Xd}{\draw[tchaccent, line width=0.8pt] (\x,\Y) rectangle ({\x+\C},{\Y-\CH});}
    }
  \end{tikzpicture}%
  \caption{\textbf{Different reference editors.} Each reference is an edit of the same source photo with the same prompt, made either by FLUX.2-Klein, which also produced the training references, or by Qwen-Image-Edit, an editor never seen in training. SlideIt follows the look of each reference.}
  \label{fig:supp_teachers}
\end{figure*}

\paragraph{Resolution.}
We vary the training resolution, \ie the size at which the edit is rendered and the loss is computed (\cref{tab:supp_res}). SigLIP~2 is pretrained at fixed input sizes with position embeddings learned for that patch grid, and only a 256\,px and a 512\,px version are available. We therefore keep the encoder as pretrained: at 512\,px we use its 512\,px version, and at 128\,px and 1024\,px we resize the images to its 256\,px input. The 128\,px model thus sees only 128\,px of detail, while the 1024\,px model isolates the effect of computing the loss at a higher resolution. At test time, every model renders at full resolution: the parameters are predicted once at low resolution and applied directly to the full-resolution photo, which gives the same look at every size (\cref{fig:supp_res}). The resolution barely matters, as a global color look is already visible at low resolution. We use 256\,px because it has the highest $\mathrm{Over}_{\mathrm{Trad}}$, $\mathrm{Over}_{\mathrm{VQA}}$, and VQA-edit scores and the lowest MS-SWD, and it is the native input of the standard SigLIP~2 encoder.
\begin{table}[t!]
\centering
\caption{Training resolution (images and loss). The encoder is SigLIP~2 B/16-256 in every row except 512\,px (B/16-512). At 128\,px and 1024\,px the images are resized to the encoder's 256\,px input.}
\label{tab:supp_res}
\footnotesize
\setlength{\tabcolsep}{1.6pt}%
\setlength{\aboverulesep}{0.3ex}\setlength{\belowrulesep}{0.3ex}%
\begin{tabular}{@{}lcccccc@{}}
\toprule
& \multicolumn{2}{c}{Overall} & \multicolumn{2}{c}{Content} & \multicolumn{2}{c}{Fidelity} \\
\cmidrule(lr){2-3} \cmidrule(lr){4-5} \cmidrule(l){6-7}
Input & Trad. $\uparrow$ & VQA$\uparrow$ & SSIM$\uparrow$ & VQA-id$\downarrow$ & MS-SWD$\downarrow$ & VQA-edit$\uparrow$ \\
\midrule
128\,px & .822 & .772 & \textbf{.985} & \textbf{.009} & 3.14 & .778 \\
256\,px (ours) & \textbf{.824} & \textbf{.780} & .984 & .010 & \textbf{3.09} & \textbf{.788} \\
512\,px & .821 & .777 & .982 & .011 & 3.10 & .786 \\
1024\,px & .819 & .776 & .983 & .011 & 3.17 & .784 \\
\bottomrule
\end{tabular}
\end{table}

\paragraph{Other reference sources.}
\Cref{tab:supp_teachers} evaluates all methods with two sets of test references: the FLUX.2-Klein edits of Table~1 of the main paper, and edits of the same photos, with the same prompts and pairings, made by Qwen-Image-Edit, an editor never used in training.
The Qwen-Image-Edit references are closer to the input (Input MS-SWD 16.17 \vs 18.99), so MS-SWD is lower for every method. SlideIt keeps the best overall scores ($\mathrm{Over}_{\mathrm{Trad}}$ and $\mathrm{Over}_{\mathrm{VQA}}$) and the best VQA-edit on both sets. ModFlows remains the closest competitor and reaches a slightly lower MS-SWD with the Qwen-Image-Edit references (2.70 \vs 2.90). \Cref{fig:supp_teachers} shows two inputs with the reference made by each editor and the corresponding SlideIt result.

\begin{table}[t!]
\centering
\caption{Test references made by Qwen-Image-Edit instead of FLUX.2-Klein (same 1{,}150 LSDIR cases and pairings as in Table 1 of the main paper). $\mathrm{Over}_{\mathrm{Trad}}$ is normalized by each set's Input MS-SWD. Best in \textbf{bold}, second \underline{underlined}.}
\label{tab:supp_teachers}
\footnotesize
\setlength{\tabcolsep}{1.0pt}%
\setlength{\aboverulesep}{0.3ex}\setlength{\belowrulesep}{0.3ex}%
\newcommand{\g}[1]{\textcolor{gray}{#1}}%
\begin{tabular}{@{}lcccccc@{}}
\toprule
& \multicolumn{2}{c}{Overall} & \multicolumn{2}{c}{Content} & \multicolumn{2}{c}{Fidelity} \\
\cmidrule(lr){2-3} \cmidrule(lr){4-5} \cmidrule(l){6-7}
Method & Trad.$\uparrow$ & VQA$\uparrow$ & SSIM$\uparrow$ & VQA-id$\downarrow$ & MS-SWD$\downarrow$ & VQA-edit$\uparrow$ \\
\midrule
\multicolumn{7}{@{}l}{\emph{FLUX.2-Klein references (Table 1, main paper)}} \\
\g{Input (no edit)} & \g{.000} & \g{.008} & \g{1.000} & \g{.000} & \g{18.99} & \g{.008} \\
FLUX.2-Klein & .212 & .243 & .828 & .322 & 14.14 & .358 \\
AceTone & .165 & .212 & \textbf{.997} & \underline{.002} & 15.84 & .213 \\
VeraRetouch & .095 & .123 & .973 & .040 & 17.14 & .127 \\
PhotoNAS & .629 & .643 & .873 & .076 & 5.32 & .692 \\
SA-LUT & .280 & .429 & .980 & .023 & 13.57 & .442 \\
Deep Preset & .189 & .223 & .918 & .006 & 15.09 & .225 \\
D-LUT & .339 & .612 & .989 & \textbf{.001} & 12.48 & .612 \\
ModFlows & \underline{.807} & \underline{.765} & .965 & .014 & \underline{3.12} & \underline{.776} \\
ColorFM-L & .701 & .681 & .986 & .009 & 5.49 & .686 \\
PETAL & .580 & .659 & .992 & .004 & 7.88 & .662 \\
CanonCGT & .106 & .053 & \underline{.996} & \textbf{.001} & 16.96 & .053 \\
SlideIt (ours) & \textbf{.824} & \textbf{.780} & .984 & .010 & \textbf{3.09} & \textbf{.788} \\
\midrule
\multicolumn{7}{@{}l}{\emph{Qwen-Image-Edit references}} \\
\g{Input (no edit)} & \g{.000} & \g{.008} & \g{1.000} & \g{.000} & \g{16.17} & \g{.008} \\
FLUX.2-Klein & .162 & .202 & .832 & .342 & 13.01 & .298 \\
AceTone & .127 & .126 & \textbf{.998} & \textbf{.001} & 14.11 & .126 \\
VeraRetouch & $-$.004 & .108 & .980 & .017 & 16.23 & .109 \\
PhotoNAS & .627 & .620 & .881 & .046 & 4.66 & .648 \\
SA-LUT & .268 & .419 & .986 & .018 & 11.77 & .429 \\
Deep Preset & .214 & .210 & .921 & .004 & 12.42 & .211 \\
D-LUT & .358 & .536 & .987 & \textbf{.001} & 10.30 & .537 \\
ModFlows & \underline{.809} & \underline{.757} & .972 & .008 & \textbf{2.70} & \underline{.762} \\
ColorFM-L & .696 & .650 & .992 & .005 & 4.83 & .653 \\
PETAL & .552 & .652 & .995 & \textbf{.001} & 7.20 & .653 \\
CanonCGT & .122 & .060 & \underline{.996} & \textbf{.001} & 14.18 & .060 \\
SlideIt (ours) & \textbf{.812} & \textbf{.801} & .989 & .004 & \underline{2.90} & \textbf{.804} \\
\bottomrule
\end{tabular}
\end{table}

\section{User Study}
\label{sec:userstudy}

\begin{figure}[t]
\centering
\includegraphics[width=\linewidth]{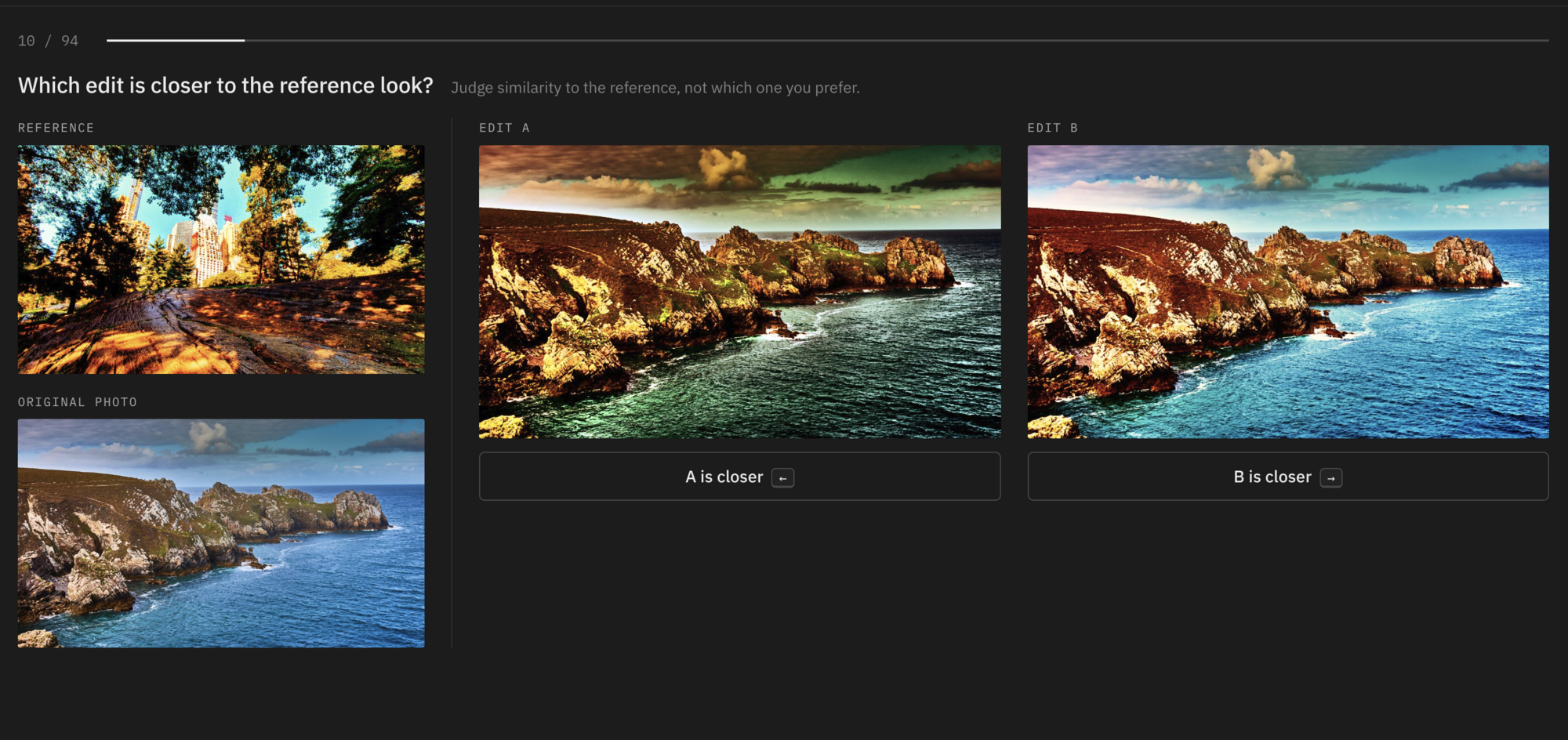}
\caption{Example of our experimental setup. Each trial shows a reference, the input photo, and the edits of two methods, in random order and without method names.}
\label{fig:supp_study_ui}
\end{figure}

\paragraph{Protocol.}
The study is a two-alternative forced choice. Each trial shows a reference, the input photo, and the edits of two methods, in random order and without method names (\cref{fig:supp_study_ui}). Participants were told: \emph{``Choose the edit whose look is closest to the reference. We are not asking which edit you like more. Compare the colors, tones, contrast, and mood of each edit with the reference. The reference is a different scene on purpose, so judge the look, not the content.''} 

Six methods are compared (15 pairs): SlideIt, ModFlows, ColorFM-L, PETAL, PhotoNAS, and AceTone. The study has six test styles (Sunrise, Rainy Day, Amélie, Desert, Old Masters, 1980s Photo), each with one fixed reference (a FLUX.2-Klein edit of a different photo) and 25 LSDIR photos.
Each participant does 90 trials (6 styles $\times$ 15 pairs, every photo is different, each method is shown equally often on each side) plus 4 catch trials, in which one option is the unedited photo. Pairs are assigned to photos so that all (photo, pair) combinations are shown almost equally often across participants.

\paragraph{Participants.}
47 participants completed the study. We removed 2 who failed the color-vision screening at the start (at least two of three red--green plates read wrong), leaving 45. No participant chose the unedited photo in more than one catch trial, our exclusion rule. 

\paragraph{Results.}
We fit Bradley--Terry and Thurstone Case~V scores to the 4{,}050 votes (\cref{tab:supp_study}). Both give the same ranking. SlideIt and ModFlows are clearly preferred over the other four methods, with our method slightly preferred over ModFlows. Furthermore, our method allows for further interactive fine-tuning, in contrast to the fixed output nature of ModFlows. 

\begin{table}[t!]
\centering
\caption{User study scores (45 participants, 4{,}050 votes), centered at 0, higher is closer to the reference look. Bradley--Terry in logits, Thurstone in standard deviations. CIs: bootstrap over participants.}
\label{tab:supp_study}
\footnotesize
\setlength{\tabcolsep}{4pt}
\begin{tabular}{@{}lcccc@{}}
\toprule
& \multicolumn{2}{c}{Bradley--Terry} & \multicolumn{2}{c}{Thurstone Case V} \\
\cmidrule(lr){2-3} \cmidrule(l){4-5}
Method & Score & 95\,\% CI & Score & 95\,\% CI \\
\midrule
SlideIt (ours) & \textbf{0.84} & [0.74, 0.96] & \textbf{0.49} & [0.43, 0.56] \\
ModFlows & 0.82 & [0.74, 0.92] & 0.48 & [0.43, 0.54] \\
ColorFM-L & 0.37 & [0.27, 0.47] & 0.21 & [0.16, 0.27] \\
PETAL & 0.31 & [0.20, 0.42] & 0.17 & [0.11, 0.24] \\
PhotoNAS & $-$0.22 & [$-$0.38, $-$0.09] & $-$0.15 & [$-$0.24, $-$0.07] \\
AceTone & $-$2.12 & [$-$2.34, $-$1.91] & $-$1.21 & [$-$1.32, $-$1.11] \\
\bottomrule
\end{tabular}
\end{table}

\section{Additional Qualitative Results}
\label{sec:images}

\begin{figure*}[t]
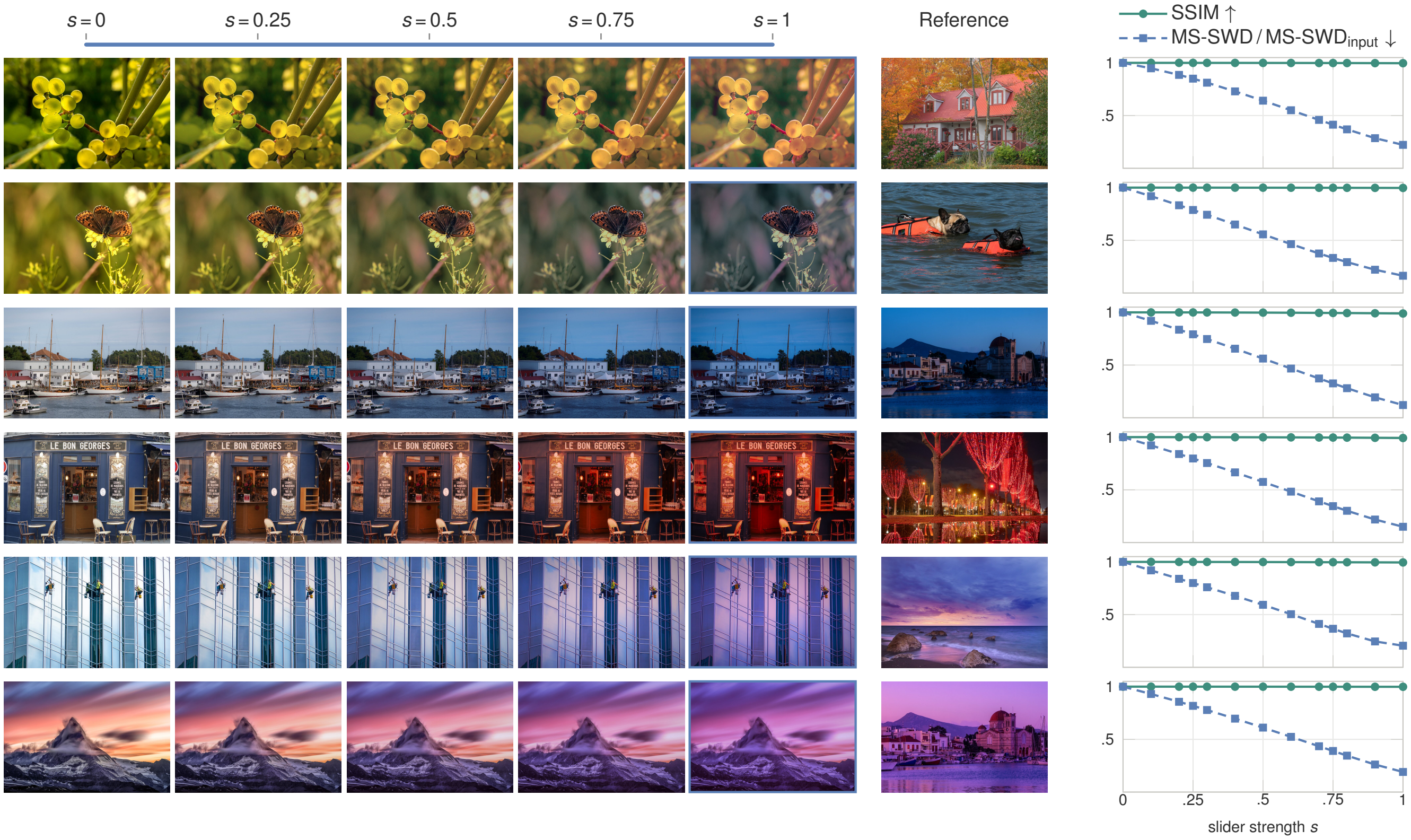

  \centering
  \def\slDir{fig/supp/slider}%
  \def\slRows{wp167__wy311, wp143__wy086, 0002560__fx_blue_evening_wf057, 0001510__wy021, 0002349__wy347, wp018__fx_lilac_dusk_wf057}%
  \colorlet{slaccent}{slAccent}\colorlet{slink}{slInk}\colorlet{slmute}{slMute}\colorlet{slline}{slLine}%
  \sffamily
  \begin{tikzpicture}[x=1pt, y=1pt, every node/.style={inner sep=0pt, text=slink}]
    \pgfmathsetmacro{\TW}{\textwidth}\pgfmathsetmacro{\G}{2}\pgfmathsetmacro{\GR}{7}\pgfmathsetmacro{\GP}{27}%
    \pgfmathsetmacro{\AW}{0.2*\TW}%
    \pgfmathsetmacro{\C}{(\TW-\AW-\GP-\GR-5*\G)/6}\pgfmathsetmacro{\CH}{\C*2/3}%
    \pgfmathsetmacro{\RG}{5}%
    \foreach \i/\s in {0/0, 1/0.25, 2/0.5, 3/0.75, 4/1}{
      \pgfmathsetmacro{\xc}{\i*(\C+\G)+\C/2}%
      \node[font=\scriptsize, anchor=base] at (\xc,11) {\textit{s}\,=\,\s};
      \draw[slmute, line width=0.5pt] (\xc,6.4) -- (\xc,8.6);
    }
    \draw[slaccent, line width=1.4pt, line cap=round] ({\C/2},4.6) -- ({4*(\C+\G)+\C/2},4.6);
    \pgfmathsetmacro{\XR}{5*(\C+\G)+\GR}%
    \node[font=\scriptsize, anchor=base] at ({\XR+\C/2},11) {Reference};
    \pgfmathsetmacro{\XA}{\XR+\C+\GP}%
    \foreach \row [count=\n from 0] in \slRows {\xdef\slLast{\n}}%
    \foreach \row [count=\r from 0] in \slRows {
      \pgfmathsetmacro{\Y}{-\r*(\CH+\RG)}%
      \foreach \f [count=\i from 0] in {s000, s025, s050, s075, s100}{
        \node[anchor=north west] at ({\i*(\C+\G)},\Y) {\includegraphics[width=\C pt, height=\CH pt]{\slDir/\row/\f.jpg}};
      }
      \draw[slaccent, line width=0.8pt] ({4*(\C+\G)},\Y) rectangle ({4*(\C+\G)+\C},{\Y-\CH});
      \node[anchor=north west] at (\XR,\Y) {\includegraphics[width=\C pt, height=\CH pt]{\slDir/\row/ref.jpg}};
      \input{\slDir/\row/curve.tex}%
      \pgfmathsetmacro{\Yax}{\Y-\CH}%
      \ifnum\r=\slLast \pgfplotsset{sl xl/.style={xticklabels={0,.25,.5,.75,1}}}\else \pgfplotsset{sl xl/.style={xticklabels={}}}\fi
      \begin{axis}[at={(\XA pt,\Yax pt)}, anchor=south west, scale only axis, width=\AW pt, height=\CH pt,
          xmin=0, xmax=1, ymin=0, ymax=1.05, xtick={0,0.25,0.5,0.75,1}, ytick={0,0.5,1}, yticklabels={,.5,1},
          sl xl,
          every tick label/.append style={font=\fontsize{5.5}{6}\selectfont\sffamily, text=slink},
          axis line style={slline}, major tick style={slline}, grid=major, grid style={slline!40},
          yticklabel style={xshift=-3pt}, xticklabel style={yshift=-0.5pt},
          legend style={font=\scriptsize\sffamily, at={(-0.02,1.06)}, anchor=south west, draw=none, fill=none,
                        inner sep=0pt, row sep=0pt, nodes={inner sep=1pt}},
          legend cell align=left]
        \addplot[slThird, line width=0.8pt, mark=*, mark size=1.1pt] coordinates {\slSSIM};
        \ifnum\r=0 \addlegendentry{SSIM $\uparrow$}\fi
        \addplot[slaccent, line width=0.8pt, densely dashed, mark=square*, mark size=1.0pt, mark options={solid}]
          coordinates {\slSWD};
        \ifnum\r=0 \addlegendentry{MS-SWD\,/\,MS-SWD\textsubscript{input} $\downarrow$}\fi
      \end{axis}
      \xdef\slN{\r}%
    }
    \pgfmathsetmacro{\Yb}{-\slN*(\CH+\RG)-\CH-10}%
    \node[font=\fontsize{5.5}{6}\selectfont, anchor=north] at ({\XA+\AW/2},\Yb) {slider strength \textit{s}};
  \end{tikzpicture}%
  \caption{\textbf{Single-slider strength.} Each row goes from the input ($s{=}0$) to the full edit ($s{=}1$) for one
  reference. Right: SSIM to the input and MS-SWD to the reference normalized by that of the input, for each row. Content is
  preserved at every step (green line) while the distance to the reference decreases steadily (blue line).}
  \label{fig:supp_slider}
\end{figure*}

\Cref{fig:supp_refgrid_a,fig:supp_refgrid_b} apply several references (top row) to several inputs (left column).
Reading along a row shows the same input edited with different styles: the look follows each reference while the content of the photo stays the same.
Reading down a column shows the same reference applied to different inputs: the look is transferred consistently across scenes. 
None of the images in \cref{fig:supp_refgrid_a,fig:supp_refgrid_b,fig:supp_slider} were used for training or validation. The inputs are public-domain photos and LSDIR test photos; the latter are paired with new references, so none of these input--reference pairs appears in our test set.

\begin{figure*}[t]
  \centering
  \def\rgDir{fig/supp/refgrid/provasoftmoltes}%
  \def\rgRows{1,2,3,4,5,6,7}%
  \colorlet{rgaccent}{slAccent}\colorlet{rgink}{slInk}\colorlet{rgmute}{slMute}%
  \sffamily
  \begin{tikzpicture}[x=1pt, y=1pt, every node/.style={inner sep=0pt, text=rgink},
      hdr/.style={font=\footnotesize, anchor=base}]
    \pgfmathsetmacro{\TW}{\textwidth}\pgfmathsetmacro{\g}{2}\pgfmathsetmacro{\G}{6}%
    \pgfmathsetmacro{\C}{(\TW-\G-4*\g)/6}\pgfmathsetmacro{\CH}{\C*2/3}%
    \node[hdr, rotate=90, anchor=south] at ({\C-2},{-\CH/2}) {Reference};
    \foreach \j in {1,...,5}{
      \node[anchor=north west] at ({\C+\G+(\j-1)*(\C+\g)},0) {\includegraphics[width=\C pt, height=\CH pt]{\rgDir/ref\j.jpg}};
    }
    \pgfmathsetmacro{\Yo}{-\CH-\G}%
    \foreach \i [count=\k from 0] in \rgRows {
      \pgfmathsetmacro{\Y}{\Yo-\k*(\CH+\g)}%
      \node[anchor=north west] at (0,\Y) {\includegraphics[width=\C pt, height=\CH pt]{\rgDir/r\i_input.jpg}};
      \foreach \j in {1,...,5}{
        \node[anchor=north west] at ({\C+\G+(\j-1)*(\C+\g)},\Y) {\includegraphics[width=\C pt, height=\CH pt]{\rgDir/r\i_c\j.jpg}};
      }
      \xdef\rgK{\k}%
    }
    \pgfmathsetmacro{\Yb}{\Yo-(\rgK+1)*(\CH+\g)-9}%
    \node[hdr] at ({\C/2},\Yb) {Input};
    \node[hdr, text=rgaccent] at ({\C+\G+2*(\C+\g)+\C/2},\Yb) {SlideIt with each reference};
  \end{tikzpicture}%
  \caption{\textbf{One look per reference.} SlideIt applied to each input (left) with each reference (top).}
  \label{fig:supp_refgrid_a}
\end{figure*}

\begin{figure*}[t]
  \centering
  \def\rgDir{fig/supp/refgrid/provamoltes2bo}%
  \def\rgRows{1,2,3,4,5,6,7}%
  \colorlet{rgaccent}{slAccent}\colorlet{rgink}{slInk}\colorlet{rgmute}{slMute}%
  \sffamily
  \begin{tikzpicture}[x=1pt, y=1pt, every node/.style={inner sep=0pt, text=rgink},
      hdr/.style={font=\footnotesize, anchor=base}]
    \pgfmathsetmacro{\TW}{\textwidth}\pgfmathsetmacro{\g}{2}\pgfmathsetmacro{\G}{6}%
    \pgfmathsetmacro{\C}{(\TW-\G-4*\g)/6}\pgfmathsetmacro{\CH}{\C*2/3}%
    \node[hdr, rotate=90, anchor=south] at ({\C-2},{-\CH/2}) {Reference};
    \foreach \j in {1,...,5}{
      \node[anchor=north west] at ({\C+\G+(\j-1)*(\C+\g)},0) {\includegraphics[width=\C pt, height=\CH pt]{\rgDir/ref\j.jpg}};
    }
    \pgfmathsetmacro{\Yo}{-\CH-\G}%
    \foreach \i [count=\k from 0] in \rgRows {
      \pgfmathsetmacro{\Y}{\Yo-\k*(\CH+\g)}%
      \node[anchor=north west] at (0,\Y) {\includegraphics[width=\C pt, height=\CH pt]{\rgDir/r\i_input.jpg}};
      \foreach \j in {1,...,5}{
        \node[anchor=north west] at ({\C+\G+(\j-1)*(\C+\g)},\Y) {\includegraphics[width=\C pt, height=\CH pt]{\rgDir/r\i_c\j.jpg}};
      }
      \xdef\rgK{\k}%
    }
    \pgfmathsetmacro{\Yb}{\Yo-(\rgK+1)*(\CH+\g)-9}%
    \node[hdr] at ({\C/2},\Yb) {Input};
    \node[hdr, text=rgaccent] at ({\C+\G+2*(\C+\g)+\C/2},\Yb) {SlideIt with each reference};
  \end{tikzpicture}%
  \caption{\textbf{One look per reference.} SlideIt applied to each input (left) with each reference (top).}
  \label{fig:supp_refgrid_b}
\end{figure*}

\Cref{fig:supp_slider} shows more examples of the single strength slider. Each row goes from the input ($s{=}0$) to the full edit ($s{=}1$), and the curves on the right, computed for that row, show that the content is preserved at every step while the distance to the reference decreases steadily with $s$.

\end{document}